\documentclass[10pt,twocolumn,letterpaper]{article}
\usepackage{times}
\usepackage[dvipsnames]{xcolor}
\usepackage{graphicx,amsmath,amssymb,booktabs}
\usepackage[numbers,sort&compress]{natbib}
\usepackage{etoolbox}
\usepackage[format=plain,labelformat=simple,labelsep=period,font=small,compatibility=false]{caption}
\usepackage[hyphens]{url}
\usepackage{enumitem}
\setlist[itemize]{noitemsep,leftmargin=*,topsep=0pt}

\makeatletter
\font\paceSubsectionFont=ptmb scaled 1100
\font\paceSubsubsectionFont=ptmb scaled 1000
\renewcommand{\@seccntformat}[1]{\csname the#1\endcsname\kern0pt.~}
\renewcommand{\section}{\@startsection{section}{1}{\z@}
  {-10pt plus -2pt minus -2pt}{7pt}{\large\bfseries}}
\renewcommand{\subsection}{\@startsection{subsection}{2}{\z@}
  {-8pt plus -2pt minus -2pt}{5pt}{\paceSubsectionFont}}
\renewcommand{\subsubsection}{\@startsection{subsubsection}{3}{\z@}
  {-6pt plus -2pt minus -2pt}{3pt}{\paceSubsubsectionFont}}
\makeatother

\usepackage[T1]{fontenc}
\usepackage[utf8]{inputenc}
\usepackage{microtype}
\usepackage{latexsym}
\usepackage{multirow}
\usepackage{array}
\usepackage{colortbl}

\newcommand{\tablevalue}[2][2.25em]{\makebox[#1][r]{#2}}

\definecolor{pacehighlight}{RGB}{230,247,253}
\makeatletter
\newcommand{\pacehighlightrow}{%
  \noalign{%
    \begingroup
      \color{pacehighlight}%
      \hrule height \dimexpr\ht\@arstrutbox+\dp\@arstrutbox\relax
      \kern-\dimexpr\ht\@arstrutbox+\dp\@arstrutbox\relax
    \endgroup
  }%
}
\newcommand{\pacehighlightmainrow}{%
  \omit &\multispan{13}{%
    \color{pacehighlight}%
    \leaders\hrule height \dimexpr\ht\@arstrutbox+\dp\@arstrutbox\relax\hfill
  }\cr
  \noalign{\kern-\dimexpr\ht\@arstrutbox+\dp\@arstrutbox\relax}%
}
\makeatother

\definecolor{paceblue}{rgb}{0.21,0.49,0.74}
\usepackage[breaklinks,colorlinks,allcolors=paceblue]{hyperref}

\title{PACE: Predicting Action-Critical Evidence for KV Cache\\
Compression in GUI Agents}

\newcommand{\uestc}{University of Electronic Science and\\Technology of China}
\newcommand{\paceauthor}[4]{%
  \begin{minipage}[t]{0.32\textwidth}\centering
    {\fontsize{10.95}{12}\selectfont #1\par}
    {\fontsize{9}{10.4}\selectfont
      #2\par #3\par
      \ifstrempty{#4}{}{\href{mailto:#4}{\nolinkurl{#4}}\par}}%
  \end{minipage}}
\author{%
  \setlength{\tabcolsep}{0.007\textwidth}%
  \urlstyle{same}%
  \begin{tabular}{@{}ccc@{}}
    \paceauthor{Haoxiang Lei}{\uestc}{Chengdu, China}{haoxianglei26@gmail.com} &
    \paceauthor{Weikai Xu}{Nanyang Technological\\University}{Singapore}{WEIKAI002@e.ntu.edu.sg} &
    \paceauthor{Yuhang Zhan}{\uestc}{Chengdu, China}{agooostoo@gmail.com} \\
    \noalign{\vskip 6pt}
    \paceauthor{Yunren Feng}{\uestc}{Chengdu, China}{yunrengfeng@gmail.com} &
    \paceauthor{Silin Zhou}{\uestc}{Chengdu, China}{zhousilinxy@gmail.com} &
    \paceauthor{Zhuo Chen}{\uestc}{Chengdu, China}{suansuannnn@gmail.com} \\
    \noalign{\vskip 6pt}
    \multicolumn{3}{c}{%
      \begin{tabular}[t]{@{}cc@{}}
        \paceauthor{Lisi Chen}{\uestc}{Chengdu, China}{lchen012@e.ntu.edu.sg} &
        \paceauthor{Shuo Shang}{\uestc}{Chengdu, China}{jedi.shang@gmail.com}
      \end{tabular}}
  \end{tabular}}

\makeatletter
\let\pace@textbottom\@textbottom
\def\@textbottom{\ifnum\c@page=1\relax\vskip 0pt plus 1fil\else\pace@textbottom\fi}
\renewcommand{\@maketitle}{%
  \begingroup\centering
    \vspace*{-34pt}%
    {\fontsize{17}{18}\selectfont\bfseries\@title\par}
    \vspace{8pt}%
    {\hypersetup{urlcolor=black}\@author\par}
    \vspace{2pt}%
  \endgroup}
\makeatother
\renewenvironment{abstract}{%
  \par\noindent{\large\bfseries Abstract\par}\nobreak\vspace{2pt}%
  \normalfont\fontsize{10}{11.2}\selectfont\noindent\ignorespaces
}{\par}
\hypersetup{
  pdftitle={PACE: Predicting Action-Critical Evidence for KV Cache Compression in GUI Agents},
  pdfauthor={Haoxiang Lei, Weikai Xu, Yuhang Zhan, Yunren Feng, Silin Zhou, Zhuo Chen, Lisi Chen, Shuo Shang}
}

\begin{document}
\maketitle

\begin{abstract}
Graphical user interface (GUI) agents powered by vision-language models use high-resolution screenshots to operate mobile, desktop, and web interfaces.
The resulting long multimodal interaction histories increase key-value (KV) cache storage requirements and decoding costs, raising action latency and reducing prediction accuracy.
However, existing KV cache compression methods often select entries using prefill attention and representations, which may not reflect the information needed for precise localization during action generation.
Meanwhile, averaging attention over all response queries may further dilute the localization signal associated with coordinate queries.
To address these challenges, we introduce \textbf{PACE}, a framework for \underline{\textbf{P}}redicting \underline{\textbf{A}}ction-\underline{\textbf{C}}ritical \underline{\textbf{E}}vidence for KV cache compression in GUI agents, which trains a prefill importance predictor using supervision from responses generated by a frozen teacher with the full KV cache, allowing KV selection to anticipate the information needed during action generation.
To preserve the localization signal in this supervision, Localization-focused Supervision (LFS) assigns greater weight to coordinate queries when aggregating Joint-KV sensitivities into teacher importance scores.
Experiments on five GUI benchmarks and two backbones show that PACE improves performance at low prompt token retention ratios, reaching 38.01\% accuracy on ScreenSpot-Pro using UI-TARS-1.5-7B at 3\% retention, exceeding the strongest evaluated baseline's 37.19\% even at 10\% retention.
\end{abstract}
\begin{figure}[!t]
    \centering
    \includegraphics[width=\columnwidth,alt={GUI attention overlays and plots comparing prefill and generation KV overlap and target attention enrichment across decoder layers.}]{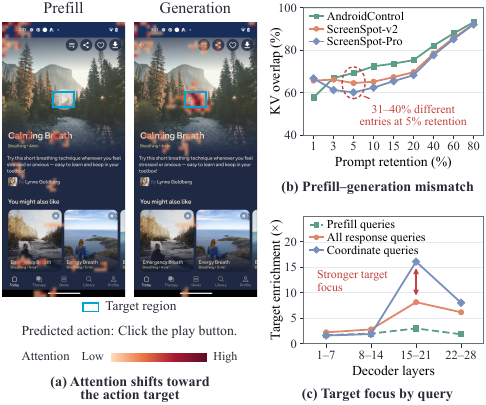}
    \caption{Motivation for PACE on UI-TARS-1.5-7B. (a) Given ``listen to the sounds of nature,'' generation attention shifts toward the play button. (b) Prefill attention and attention averaged over all response queries select different Top-$K$ KV entries. Retention settings are plotted at equal spacing. (c) Coordinate queries show higher target attention enrichment than the response average in later layers. Enrichment measures attention concentration on the target while accounting for its size.}
    \label{fig:motivation}
\end{figure}

\section{Introduction}
\label{sec:introduction}

Vision-language models have enabled graphical user interface (GUI) agents to follow natural-language instructions and operate mobile, desktop, and web interfaces through screenshots~\cite{cheng2024seeclick,qin2025uitars,wang2025opencua,xu2025aguvis}.
Accurate interaction requires preserving fine visual details, such as small buttons and text fields~\cite{hong2024cogagent,li2025screenspotpro}, while interaction histories provide context for subsequent actions~\cite{lu2025guiodyssey}.
High resolution screenshots and interaction histories produce long multimodal prompts, increasing key--value (KV) cache storage and the cost of accessing cached information during decoding~\cite{tu2025vlcache,huang2026guikv,han2026starkv}.
These costs make responsive interaction more demanding under limited computational resources~\cite{zhou2026stlite}.
Compressing the KV cache while preserving the information needed for accurate action prediction is therefore important for efficient GUI agents. Existing methods reduce these costs through attention-based KV selection and budget allocation~\cite{li2024snapkv,cai2024pyramidkv}, or learned retention policies~\cite{lancucki2025dms,moschella2026kvp}. ForesightKV learns KV eviction policies for long reasoning in large language models using future attention supervision and reinforcement learning~\cite{dong2026foresightkv}. For GUI agents, compression methods further incorporate spatial saliency, redundancy across screenshots, and attention head specialization to guide KV retention~\cite{huang2026guikv,zhou2026stlite,han2026starkv}.

However, GUI agents often need to locate small controls in dense, high resolution interfaces, where even a slight coordinate error can cause an action to fail~\cite{gou2025uground}.
The information needed for such precise localization may receive limited attention during prefilling, yet become a focus of attention when the agent generates the action.
Figure~\ref{fig:motivation}(a) illustrates this shift: an instruction to listen to the sounds of nature requires locating the play button, which receives more focused attention during action generation than during prefilling.
Figure~\ref{fig:motivation}(b) quantifies this mismatch by comparing the Top-$K$ KV entries selected using prefill attention and attention averaged over all response queries.
At 5\% retention, the overlap is 60.2\%--69.3\% across the three benchmarks.
This mismatch suggests that prefill attention may overlook entries prioritized during action generation, motivating the use of response queries to supervise KV importance prediction.
Within the generated response, queries predicting different types of tokens may attend to different information.
Figure~\ref{fig:motivation}(c) compares target attention enrichment across decoder layer groups for prefill queries, all response queries, and coordinate queries.
Enrichment measures how strongly attention concentrates on the target while accounting for its size, with higher values indicating greater concentration.
In later layers, coordinate queries show higher enrichment than the average over all response queries, with the largest gap in layers 15--21.
This suggests that averaging attention over the entire response can dilute the localization signal from coordinate queries, motivating greater weight for these queries when constructing supervision for KV retention.

To address these challenges, we introduce \textbf{PACE}, a framework for \textbf{predicting action critical evidence} for KV cache compression in GUI agents.
PACE trains a lightweight prefill importance predictor using supervision from responses generated by a frozen teacher with the full KV cache, allowing KV selection to anticipate the information needed during action generation.
To emphasize localization in this supervision, Localization-focused Supervision (LFS) assigns greater weight to coordinate queries while retaining signals from other action and reasoning queries.
To account for KV content as well as attention weights, we use Joint-KV sensitivity~\cite{gu2026obcache} to measure each entry's local influence on the attention output.
LFS aggregates these sensitivities into teacher importance scores, whose rankings supervise the predictor through a pairwise ranking loss while the backbone remains frozen.
At inference, predicted scores guide the selection of textual and visual KV entries before action generation.
Historical screenshots may contain outdated or redundant content that competes with current-screen evidence for the limited KV budget.
PACE combines predicted importance with a recency prior to favor current and recent screenshots within a fixed visual budget, while allowing highly relevant historical entries to remain.

\begin{figure*}[t]
    \centering
    \includegraphics[width=\textwidth,alt={PACE teacher supervision and predictor training, followed by KV selection and recency-guided visual allocation during inference.}]{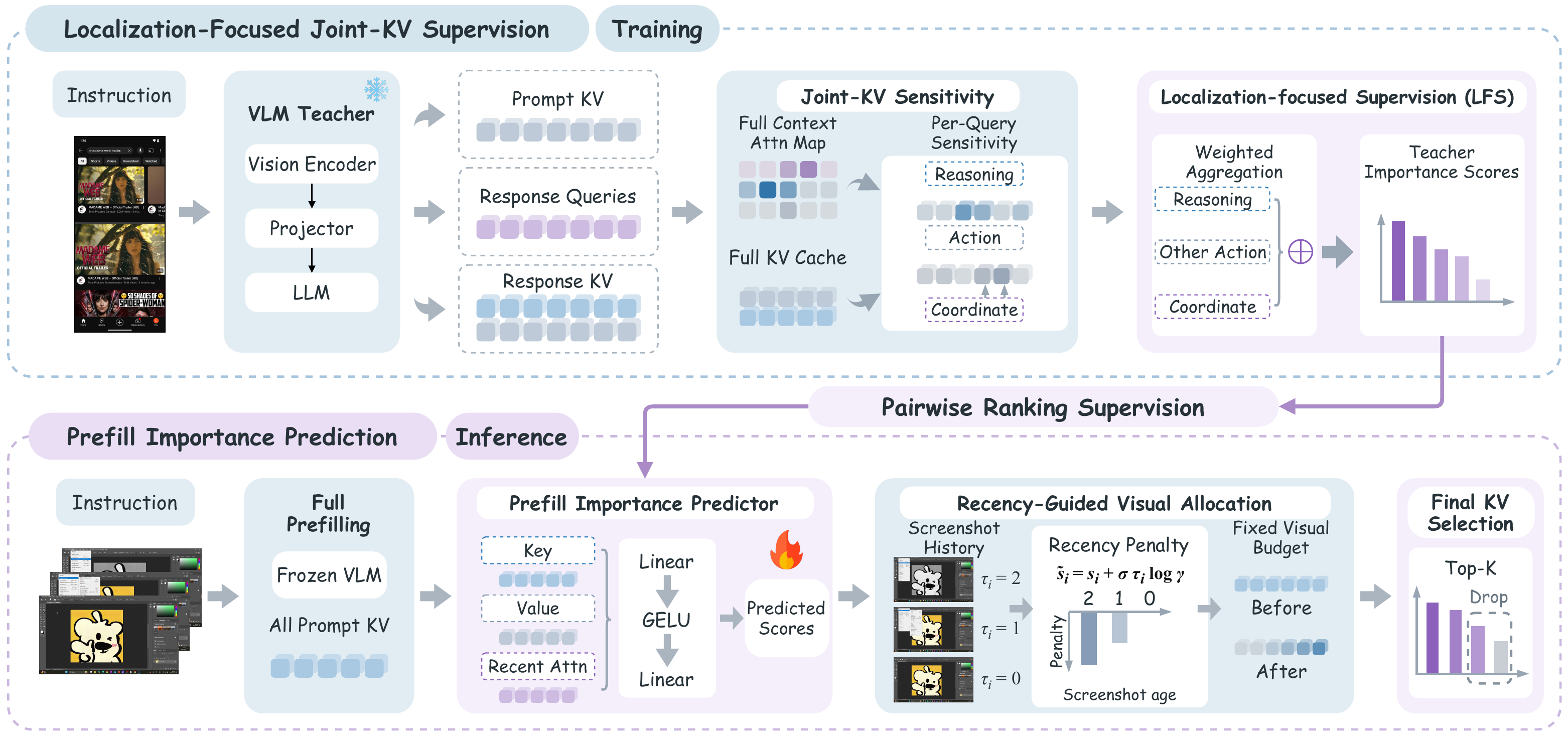}
    \caption{PACE overview. Localization-focused Joint-KV supervision trains a prefill importance predictor (top). Predicted scores guide KV retention, with a recency prior for screenshot histories (bottom).}
    \label{fig:framework}
\end{figure*}

We evaluate PACE with UI-TARS-1.5-7B and OpenCUA-7B on five GUI benchmarks: ScreenSpot-v2, ScreenSpot-Pro, AndroidControl, AgentNetBench, and AITW, covering both current-screen inputs and screenshot histories.
Experimental results in Section~\ref{sec:experiments} show that PACE outperforms the evaluated compression baselines in 39 of 40 settings across prompt token retention ratios of 1\%, 3\%, 5\%, and 10\%.
At 1\% retention, PACE improves ScreenSpot-v2 accuracy by 44.04 percentage points over the strongest baseline with UI-TARS-1.5-7B, demonstrating its ability to preserve useful information under a very limited cache budget.
We further evaluate the UI-TARS-1.5-7B predictors on OSWorld-G, Multimodal-Mind2Web, and GUI-Odyssey without further training.
PACE outperforms the evaluated baselines on all three benchmarks at every tested retention ratio, showing that the learned retention policy transfers to additional desktop, web, and mobile tasks.
In decoding experiments on AgentNetBench with UI-TARS-1.5-7B at 5\% retention, PACE also reduces time per output token by 40.5\% and decode peak memory by 19.0\% relative to Full Cache.

Our main contributions are summarized as follows:
\begin{itemize}
    \item We propose PACE, a framework that distills KV importance from responses generated with the full KV cache into a prefill importance predictor.
    The predictor guides textual and visual KV retention before action generation, supporting current-screen inputs and screenshot histories.

    \item We combine LFS and Joint-KV sensitivity to construct teacher importance scores that emphasize coordinate queries while accounting for attention weights and KV content.
    A recency prior guides visual allocation for screenshot histories within a fixed visual budget.

    \item Experiments on five GUI benchmarks and two backbones show that PACE outperforms the evaluated compression baselines in the vast majority of settings at low retention ratios.
    Further evaluations demonstrate generalization to three additional benchmarks and decoding efficiency gains over Full Cache.
\end{itemize}
\section{Related work}
\label{sec:related-work}

\noindent\textbf{KV Cache Compression.}
Attention-based KV selection estimates entry importance from accumulated attention or recent prefill queries~\cite{zhang2023h2o,liu2023scissorhands,li2024snapkv}.
Retention policies also preserve attention sinks and recent positions~\cite{xiao2024streamingllm}, and adapt budgets or compression policies across layers and heads~\cite{cai2024pyramidkv,ge2024fastgen,feng2025adakv,fu2025headkv}.
Other approaches reduce storage through quantization~\cite{liu2024kivi}, limit cache access through sparse attention~\cite{tang2024quest,behnam2025rocketkv}, or reconstruct omitted attention contributions using residual caches~\cite{zhan2026reskv}.
Learned approaches train eviction policies through knowledge distillation or reinforcement learning~\cite{lancucki2025dms,moschella2026kvp}.
For multimodal prompts, VL-Cache accounts for modality differences in token scoring and attention sparsity in layer budget allocation~\cite{tu2025vlcache}.
MixKV balances importance and diversity according to redundancy within each attention head~\cite{liu2026mixkv}.
BACON calibrates observation window attention with the last prefill query and suppresses noise using coherence within layers and persistence across layers~\cite{chen2026bacon}.

\noindent\textbf{Efficient GUI Agents.}
Visual token pruning and merging reduce the cost of processing image inputs~\cite{chen2024fastv,zhang2025sparsevlm,shang2025prumerge,yang2025visionzip}.
ShowUI applies GUI structure to visual token selection by representing screenshots as connected graphs~\cite{lin2025showui}.
KV cache compression for GUI agents exploits spatial structure and relationships across screenshot histories.
GUI-KV augments attention scores with spatial saliency and measures historical redundancy relative to the current screenshot~\cite{huang2026guikv}.
ST-Lite combines component-centric spatial saliency with trajectory-aware semantic gating to preserve fine UI details and filter redundant history~\cite{zhou2026stlite}.
STaR-KV adjusts token importance according to spatial specialization and temporal stability of attention subspaces~\cite{han2026starkv}.
PACE learns KV importance from response queries with greater weight on coordinate queries, providing localization-focused supervision for a prefill importance predictor.
\section{Methodology}
\label{sec:method}

\subsection{Preliminary}
\label{sec:preliminary}

A GUI agent predicts the next action from a user instruction, the current screenshot, and any available history of screenshots and actions.
These inputs are encoded as a multimodal prompt of $N$ textual and visual tokens.
The agent generates a response autoregressively, specifying the action type and arguments such as click coordinates or input text.

Prefilling the prompt produces key and value matrices $\mathbf{K},\mathbf{V}\in\mathbb{R}^{N\times d_k}$ for each layer and KV head, where $d_k$ is the head dimension.
We omit the layer and KV-head indices for clarity.
Cache positions are indexed by $i,j$, with the $i$-th rows of $\mathbf{K}$ and $\mathbf{V}$ denoted by $\mathbf{k}_i^\top$ and $\mathbf{v}_i^\top$.
During decoding, new keys and values are appended to the cache, with positions numbered continuously across the prompt and generated response.
In grouped-query attention (GQA)~\cite{ainslie2023gqa}, each KV head is shared by $G$ query heads.
For query head $g\in\{1,\ldots,G\}$, let $\mathbf{q}_t^{(g)}\in\mathbb{R}^{d_k}$ denote its query at sequence position $t$.
The model uses the hidden state at position $t$ to predict the token at position $t+1$.
With the full cache, this query attends to positions $1,\ldots,t$.
Its attention logit $z_{ti}^{(g)}$, weight $\alpha_{ti}^{(g)}$, and output $\mathbf{o}_t^{(g)}$ are computed as follows~\cite{vaswani2017attention}:
\begin{align}
z_{ti}^{(g)}
 &= \frac{(\mathbf{q}_t^{(g)})^\top\mathbf{k}_i}{\sqrt{d_k}},
\label{eq:attention-logit}\\
\alpha_{ti}^{(g)}
 &= \frac{\exp(z_{ti}^{(g)})}
          {\sum_{j=1}^{t}\exp(z_{tj}^{(g)})},
\label{eq:attention-weight}\\
\mathbf{o}_t^{(g)}
 &= \sum_{j=1}^{t}\alpha_{tj}^{(g)}\mathbf{v}_j.
\label{eq:attention-output}
\end{align}

We compress the prompt KV cache once per layer before decoding.
Given a prompt token retention ratio $\rho\in(0,1]$, the budget per layer and KV head is
\begin{equation}
B=\lfloor\rho N\rfloor.
\label{eq:cache-budget}
\end{equation}
Each layer and KV head selects its own set of prompt positions $\mathcal{S}\subseteq\{1,\ldots,N\}$, with $|\mathcal{S}|=B$, and retains the corresponding rows of $\mathbf{K}$ and $\mathbf{V}$.
Both textual and visual positions are eligible for selection.
Newly generated KV entries are retained throughout decoding.

\subsection{PACE}
\label{sec:pace}

PACE trains a prefill importance predictor from responses generated by a frozen teacher with the full KV cache (Figure~\ref{fig:framework}).
Joint-KV sensitivity measures each entry's local influence on attention outputs, and LFS aggregates these sensitivities into teacher importance scores with greater weight on coordinate queries.
Their rankings supervise the predictor through a pairwise ranking loss, with only the predictor updated during training.
At inference, predicted scores guide textual and visual KV selection before decoding, with a recency prior adjusting visual allocation for screenshot histories to favor current and recent visual evidence.

\subsubsection{Prefill Importance Prediction}
\label{sec:spatial-predictor}

We predict prompt KV importance by combining KV representations with recent prefill attention.
Keys and values provide information about query matching and attention-output content, while recent prefill attention describes each entry's access pattern within the current prompt.
For each prompt entry $i$, we construct an attention feature vector $\boldsymbol{\phi}_i$ from recent prefill queries.
For each query, attention weights to position $i$ are averaged over the $G$ query heads sharing the corresponding KV head before feature transformation.
We concatenate these features with the entry's key and value to form the predictor input vector
\begin{equation}
\mathbf{x}_i
 = [\mathbf{k}_i;\mathbf{v}_i;\boldsymbol{\phi}_i],
\label{eq:predictor-input}
\end{equation}
where $[\cdot;\cdot]$ denotes vector concatenation.
Each layer and KV head uses a separate two-layer MLP to predict an importance score $s_i$:
\begin{equation}
s_i=\mathbf{W}_2
    \operatorname{GELU}(\mathbf{W}_1\mathbf{x}_i+\mathbf{b}_1)+\mathbf{b}_2,
\label{eq:base-scorer}
\end{equation}
where $\mathbf{W}_1,\mathbf{W}_2$ are weight matrices and $\mathbf{b}_1,\mathbf{b}_2$ are biases.
The predictor learns the importance ranking provided by the localization-focused Joint-KV supervision in Section~\ref{sec:action-supervision}.
We use the predicted scores to select prompt KV entries under budget $B$, while protecting recent positions.
Let $\mathcal{R}$ denote the protected recent positions.
All remaining prompt positions form the ranking candidate set $\mathcal{I}=\{1,\ldots,N\}\setminus\mathcal{R}$.
For the score vector $\mathbf{s}=(s_i)_{i\in\mathcal{I}}$, the base selection is
\begin{equation}
\mathcal{S}_0
 = \operatorname{TopK}_{B-|\mathcal{R}|}(\mathbf{s},\mathcal{I})
   \cup\mathcal{R}.
\label{eq:topk-selection}
\end{equation}
Here, $\operatorname{TopK}_k$ returns the indices of the $k$ highest-scoring entries in the specified candidate set.
Textual and visual entries compete for the same budget.
For current-screen inputs, $\mathcal{S}_0$ is the final selection; screenshot histories additionally use the visual allocation in Section~\ref{sec:ranking-selection}.
Selected entries retain their original order and positional information.
Feature construction and cache-selection settings are detailed in Appendix~\ref{app:implementation-details}.

\subsubsection{Localization-Focused Joint-KV Supervision}
\label{sec:action-supervision}

We construct teacher importance scores for prompt KV entries using a frozen teacher's response queries, obtained with the full KV cache.
For GUI localization, an entry may carry information that distinguishes the target from other locations even when its attention weight is low.
Attention weights alone do not capture this distinction, since an entry's influence on the attention output also depends on its key and value.
We therefore use Joint-KV sensitivity~\cite{gu2026obcache} to measure their joint local effects.
For a response query at position $t$, we jointly scale prompt entry $i$'s key and value by $1+\epsilon$, holding the query and all other entries fixed.
Let $\mathbf{r}_{ti}^{(g)}$ denote the derivative of $\mathbf{o}_t^{(g)}$ with respect to $\epsilon$ at zero.
We define the Joint-KV sensitivity $\delta_{ti}$ as its squared norm averaged over the associated query heads:
\begin{align}
\mathbf{r}_{ti}^{(g)}
 &= \alpha_{ti}^{(g)}
    \big[\mathbf{v}_i+z_{ti}^{(g)}
         (\mathbf{v}_i-\mathbf{o}_t^{(g)})\big],
\label{eq:joint-kv-contribution}\\
\delta_{ti}
 &= \frac{1}{G}\sum_{g=1}^{G}
    \lVert\mathbf{r}_{ti}^{(g)}\rVert_2^2.
\label{eq:kv-sensitivity}
\end{align}
The two terms inside the brackets capture the direct change in the value contribution and the redistribution of attention induced by the key.
Attention normalization and output computation use all causally visible KV entries; we compute $\delta_{ti}$ for rankable prompt positions $i\in\mathcal{I}$.
Our analysis of a simplified localization model identifies conditions under which selection based on Joint-KV sensitivity retains target evidence discarded by attention-based selection and preserves the preference for the correct coordinate candidate (Appendix~\ref{app:joint-kv-analysis}).

Motivated by the higher target attention enrichment of coordinate queries in later layers (Figure~\ref{fig:motivation}(c)), LFS emphasizes these queries while retaining supervision from other action and reasoning queries.
Let $\mathcal{Q}_{\mathrm{coord}}$, $\mathcal{Q}_{\mathrm{other}}$, and $\mathcal{Q}_{\mathrm{reason}}$ contain queries predicting coordinate values, other action tokens, and reasoning tokens, respectively.
These groups are identified from the teacher-generated response.
For a nonempty query set $\mathcal{Q}$, let $\bar{\delta}_i(\mathcal{Q})$ denote the mean of $\delta_{ti}$ over $t\in\mathcal{Q}$.
When both action query groups are nonempty, the action component of the teacher importance score is
\begin{equation}
s_i^{\star,\mathrm{act}}
 = \lambda\bar{\delta}_i(\mathcal{Q}_{\mathrm{coord}})
   +(1-\lambda)\bar{\delta}_i(\mathcal{Q}_{\mathrm{other}}),
\label{eq:coordinate-target}
\end{equation}
where $\lambda\in[0,1]$ controls the weight assigned to coordinate queries.
Averaging within each group keeps this weight independent of the relative numbers of queries in the two groups.
When reasoning queries are also present, the teacher importance score is
\begin{equation}
s_i^\star
 = \eta s_i^{\star,\mathrm{act}}
   +(1-\eta)\bar{\delta}_i(\mathcal{Q}_{\mathrm{reason}}),
\label{eq:reasoning-target}
\end{equation}
where $\eta\in[0,1]$ controls the weight assigned to the action component.
When reasoning queries are absent, we use the action score directly, $s_i^\star=s_i^{\star,\mathrm{act}}$.

Since cache selection depends on the importance ranking, we train the predictor to reproduce the teacher's ranking using a pairwise ranking loss.
For each layer $\ell$ and KV head $h$, let $\mathcal{P}$ contain sampled pairs of rankable prompt positions.
The teacher preference $y_{ij}$ and the pairwise ranking loss $\mathcal{L}_{\ell,h}$ are computed using the teacher and predicted scores:
\begin{align}
y_{ij}
 &= \operatorname{sign}(s_i^\star-s_j^\star),
\label{eq:pairwise-preference}\\
\mathcal{L}_{\ell,h}
 &= \frac{1}{|\mathcal{P}|}\sum_{(i,j)\in\mathcal{P}}
    \log\!\left(1+\exp[-y_{ij}(s_i-s_j)]\right).
\label{eq:ranking-loss}
\end{align}
We average $\mathcal{L}_{\ell,h}$ equally over all $(\ell,h)$ combinations with valid pairs and update only the predictor parameters.
Query extraction, handling of missing query groups, and pair sampling are detailed in Appendix~\ref{app:training-settings}.

\subsubsection{Recency-Guided Visual Allocation}
\label{sec:ranking-selection}

Historical screenshots provide task context, but may also contain outdated or redundant visual content that competes with current-screen evidence for a limited cache budget.
Since the next action is executed in the current interface state, we combine predicted importance with a recency prior to favor current and recent visual evidence while allowing highly relevant historical entries to remain.

We partition the rankable positions $\mathcal{I}$ into textual entries $\mathcal{T}$ and visual entries $\mathcal{V}$.
Starting from the base selection $\mathcal{S}_0$ in Eq.~\ref{eq:topk-selection}, we preserve the selected text $\mathcal{S}_0\cap\mathcal{T}$ and the visual budget $B_{\mathrm{V}}=|\mathcal{S}_0\cap\mathcal{V}|$, and rerank visual entries according to screenshot age.
For visual entry $i$, let $\tau_i$ denote the number of interaction steps between its screenshot and the current screenshot, with $\tau_i=0$ for the current screenshot.
We adjust its predicted importance score as
\begin{equation}
\widetilde{s}_i=s_i+\sigma\,\tau_i\log\gamma,
\label{eq:temporal-prior}
\end{equation}
where $\gamma\in(0,1]$ controls the recency penalty and $\sigma$ is the population standard deviation of $\{s_i:i\in\mathcal{I}\}$ in the current layer and KV head.
Scaling by $\sigma$ adjusts the penalty to each head's score variation.
Smaller $\gamma$ imposes a stronger penalty on historical screenshots, while the current screenshot receives no penalty.
Using the adjusted visual scores $\widetilde{\mathbf{s}}$, the final selection is
\begin{equation}
\mathcal{S}
 =(\mathcal{S}_0\cap\mathcal{T})
  \cup\operatorname{TopK}_{B_{\mathrm{V}}}
       (\widetilde{\mathbf{s}},\mathcal{V})
  \cup\mathcal{R}.
\label{eq:temporal-selection}
\end{equation}
The visual Top-$K$ operation allocates the fixed visual budget across screenshots, while the total retained budget remains $|\mathcal{S}|=B$ (Figure~\ref{fig:framework}).
All screenshots participate in full prefilling, and reranking uses only predicted importance scores and screenshot age.
For a single current screenshot, all visual entries have $\tau_i=0$, and the selection reduces to $\mathcal{S}_0$.
Hyperparameter settings and implementation details are provided in Appendix~\ref{app:implementation-details}.
\section{Experiments}
\label{sec:experiments}

\begin{table*}[!t]
\centering
\caption{Main results (\%) under different prompt token retention ratios. Full Cache denotes no compression. Best compressed scores are bold; second best are underlined. Avg.\,$\Delta$ averages PACE's gains over the strongest baseline at each ratio (pp).}
\label{tab:main-results}
\begingroup
\scriptsize
\setlength{\tabcolsep}{2pt}
\renewcommand{\arraystretch}{1.0}
\begin{tabular*}{\textwidth}{@{\extracolsep{\fill}}cl*{12}{c}@{}}
\toprule
\multirow{2}{*}{Dataset} & \multirow{2}{*}{Method}
& \multicolumn{6}{c}{UI-TARS-1.5-7B}
& \multicolumn{6}{c}{OpenCUA-7B} \\
\cmidrule(lr){3-8}\cmidrule(lr){9-14}
& & 1\% & 3\% & 5\% & 10\% & \textcolor{paceblue}{Full Cache} & Avg.\,$\Delta$
  & 1\% & 3\% & 5\% & 10\% & \textcolor{paceblue}{Full Cache} & Avg.\,$\Delta$ \\
\midrule
\multicolumn{14}{c}{\textit{(a) Current-screen inputs}} \\
\midrule
 & SnapKV & 6.70 & 23.21 & 28.65 & 36.31 & \textcolor{paceblue}{42.00} &  & 23.09 & \underline{35.74} & 40.92 & 44.15 & \textcolor{paceblue}{47.06} &  \\
 & PyramidKV & 5.06 & 13.41 & 21.57 & 29.48 & \textcolor{paceblue}{42.00} &  & 17.77 & 28.59 & 32.95 & 38.39 & \textcolor{paceblue}{47.06} &  \\
 & VL-Cache & 2.91 & 5.76 & 11.70 & 18.91 & \textcolor{paceblue}{42.00} &  & 14.48 & 21.19 & 27.26 & 35.99 & \textcolor{paceblue}{47.06} &  \\
 & GUI-KV & 6.70 & 23.02 & 29.79 & 36.31 & \textcolor{paceblue}{42.00} &  & \underline{23.85} & 35.23 & 41.05 & 43.71 & \textcolor{paceblue}{47.06} &  \\
 & STaR-KV & 2.72 & 19.99 & 28.15 & \underline{37.19} & \textcolor{paceblue}{42.00} &  & 17.20 & 35.61 & \underline{41.56} & \underline{45.35} & \textcolor{paceblue}{47.06} &  \\
 & ST-Lite & \underline{6.77} & \underline{23.59} & \underline{30.11} & 36.31 & \textcolor{paceblue}{42.00} &  & 23.40 & 35.42 & 40.92 & 43.33 & \textcolor{paceblue}{47.06} &  \\
\cmidrule(lr){2-14}
\pacehighlightmainrow
\multirow{-7}{*}{\rotatebox{90}{ScreenSpot-Pro}} & \textbf{PACE} & \textbf{29.29} & \textbf{38.01} & \textbf{40.35} & \textbf{41.43} & \textcolor{paceblue}{42.00} & $+12.86$ & \textbf{42.06} & \textbf{45.79} & \textbf{45.98} & \textbf{47.00} & \textcolor{paceblue}{47.06} & $+8.59$ \\
\midrule
 & SnapKV & 16.39 & 62.12 & 77.37 & 85.49 & \textcolor{paceblue}{88.94} &  & 48.54 & \underline{82.67} & 85.76 & 88.08 & \textcolor{paceblue}{91.41} &  \\
 & PyramidKV & 17.33 & 46.05 & 56.02 & 75.73 & \textcolor{paceblue}{88.94} &  & 48.27 & 72.78 & 80.36 & 86.13 & \textcolor{paceblue}{91.41} &  \\
 & VL-Cache & 9.93 & 23.39 & 35.03 & 54.02 & \textcolor{paceblue}{88.94} &  & 31.34 & 53.03 & 65.81 & 79.28 & \textcolor{paceblue}{91.41} &  \\
 & GUI-KV & \underline{17.40} & 63.77 & \underline{78.94} & \underline{85.64} & \textcolor{paceblue}{88.94} &  & 48.52 & 82.36 & \underline{86.35} & \underline{88.96} & \textcolor{paceblue}{91.41} &  \\
 & STaR-KV & 3.10 & 44.44 & 66.21 & 84.30 & \textcolor{paceblue}{88.94} &  & 18.85 & 73.92 & 83.28 & 87.80 & \textcolor{paceblue}{91.41} &  \\
 & ST-Lite & 17.37 & \underline{64.84} & 78.59 & 85.63 & \textcolor{paceblue}{88.94} &  & \underline{48.63} & 82.65 & 85.53 & 88.65 & \textcolor{paceblue}{91.41} &  \\
\cmidrule(lr){2-14}
\pacehighlightmainrow
\multirow{-7}{*}{\rotatebox{90}{ScreenSpot-v2}} & \textbf{PACE} & \textbf{61.44} & \textbf{85.52} & \textbf{86.93} & \textbf{88.12} & \textcolor{paceblue}{88.94} & $+18.80$ & \textbf{81.33} & \textbf{90.14} & \textbf{91.19} & \textbf{92.02} & \textcolor{paceblue}{91.41} & $+12.02$ \\
\midrule
 & SnapKV & 11.00 & 17.80 & 16.00 & 22.80 & \textcolor{paceblue}{34.60} &  & \underline{5.00} & 14.20 & 18.40 & 26.80 & \textcolor{paceblue}{34.80} &  \\
 & PyramidKV & 9.60 & 14.00 & 16.60 & 19.40 & \textcolor{paceblue}{34.60} &  & 4.20 & 9.20 & 10.00 & 20.60 & \textcolor{paceblue}{34.80} &  \\
 & VL-Cache & 8.20 & 12.60 & 14.20 & 16.20 & \textcolor{paceblue}{34.60} &  & 2.20 & 5.00 & 6.20 & 8.80 & \textcolor{paceblue}{34.80} &  \\
 & GUI-KV & \underline{13.00} & \underline{19.40} & 18.00 & 23.80 & \textcolor{paceblue}{34.60} &  & 4.20 & 15.20 & \underline{20.40} & 27.00 & \textcolor{paceblue}{34.80} &  \\
 & STaR-KV & 11.60 & 15.80 & 14.20 & 22.00 & \textcolor{paceblue}{34.60} &  & 3.60 & 7.20 & 12.00 & 24.00 & \textcolor{paceblue}{34.80} &  \\
 & ST-Lite & 12.40 & 19.20 & \underline{18.40} & \underline{24.40} & \textcolor{paceblue}{34.60} &  & 4.60 & \underline{16.20} & 19.00 & \underline{28.20} & \textcolor{paceblue}{34.80} &  \\
\cmidrule(lr){2-14}
\pacehighlightmainrow
\multirow{-7}{*}{\rotatebox{90}{AndroidControl}} & \textbf{PACE} & \textbf{15.80} & \textbf{20.00} & \textbf{25.40} & \textbf{32.20} & \textcolor{paceblue}{34.60} & $+4.55$ & \textbf{15.20} & \textbf{24.80} & \textbf{31.60} & \textbf{33.80} & \textcolor{paceblue}{34.80} & $+8.90$ \\
\midrule
\multicolumn{14}{c}{\textit{(b) Screenshot-history inputs}} \\
\midrule
 & SnapKV & 0.33 & 1.09 & 1.61 & 4.43 & \textcolor{paceblue}{19.63} &  & 21.68 & 39.74 & 49.60 & 58.60 & \textcolor{paceblue}{69.72} &  \\
 & PyramidKV & 0.27 & 0.82 & 1.13 & 1.36 & \textcolor{paceblue}{19.63} &  & 17.89 & 31.83 & 37.58 & 49.05 & \textcolor{paceblue}{69.72} &  \\
 & VL-Cache & \underline{0.76} & \underline{2.18} & \underline{3.35} & \underline{8.24} & \textcolor{paceblue}{19.63} &  & 11.02 & 19.67 & 27.32 & 42.46 & \textcolor{paceblue}{69.72} &  \\
 & GUI-KV & 0.08 & 1.65 & 1.43 & 6.42 & \textcolor{paceblue}{19.63} &  & \underline{24.11} & \underline{44.51} & \underline{51.23} & 62.15 & \textcolor{paceblue}{69.72} &  \\
 & STaR-KV & 0.62 & 0.28 & 1.11 & 3.92 & \textcolor{paceblue}{19.63} &  & 16.13 & 35.86 & 46.43 & \underline{63.37} & \textcolor{paceblue}{69.72} &  \\
 & ST-Lite & 0.30 & 1.35 & 1.27 & 5.48 & \textcolor{paceblue}{19.63} &  & 22.36 & 40.34 & 47.26 & 59.60 & \textcolor{paceblue}{69.72} &  \\
\cmidrule(lr){2-14}
\pacehighlightmainrow
\multirow{-7}{*}{\rotatebox{90}{AgentNetBench}} & \textbf{PACE} & \textbf{7.22} & \textbf{17.31} & \textbf{19.13} & \textbf{20.72} & \textcolor{paceblue}{19.63} & $+12.46$ & \textbf{46.52} & \textbf{67.25} & \textbf{66.55} & \textbf{70.91} & \textcolor{paceblue}{69.72} & $+17.00$ \\
\midrule
 & SnapKV & 6.19 & \underline{12.77} & 11.98 & 15.27 & \textcolor{paceblue}{23.95} &  & 6.29 & 11.68 & 15.67 & 19.36 & \textcolor{paceblue}{21.66} &  \\
 & PyramidKV & 6.79 & 5.29 & 10.68 & 13.77 & \textcolor{paceblue}{23.95} &  & 8.78 & 11.78 & 13.47 & 16.37 & \textcolor{paceblue}{21.66} &  \\
 & VL-Cache & \underline{9.98} & 12.48 & \underline{13.87} & 17.47 & \textcolor{paceblue}{23.95} &  & \textbf{11.28} & 11.28 & 14.77 & 15.97 & \textcolor{paceblue}{21.66} &  \\
 & GUI-KV & 5.99 & 11.08 & 12.28 & \underline{19.16} & \textcolor{paceblue}{23.95} &  & 7.58 & \underline{12.87} & 16.07 & \underline{20.56} & \textcolor{paceblue}{21.66} &  \\
 & STaR-KV & 6.39 & 10.18 & 11.18 & 15.67 & \textcolor{paceblue}{23.95} &  & 4.99 & 5.79 & 7.88 & 15.07 & \textcolor{paceblue}{21.66} &  \\
 & ST-Lite & 5.09 & 10.68 & 11.08 & 16.77 & \textcolor{paceblue}{23.95} &  & 7.98 & 12.08 & \underline{16.37} & 18.66 & \textcolor{paceblue}{21.66} &  \\
\cmidrule(lr){2-14}
\pacehighlightmainrow
\multirow{-7}{*}{\rotatebox{90}{AITW}} & \textbf{PACE} & \textbf{11.88} & \textbf{21.26} & \textbf{23.55} & \textbf{26.25} & \textcolor{paceblue}{23.95} & $+6.79$ & \underline{9.58} & \textbf{15.47} & \textbf{19.36} & \textbf{21.66} & \textcolor{paceblue}{21.66} & $+1.25$ \\
\bottomrule
\end{tabular*}
\endgroup
\end{table*}

\subsection{Experimental Setup}
\label{sec:experimental-setup}

\noindent\textbf{Benchmarks.}
We evaluate PACE on five GUI benchmarks spanning current-screen and screenshot-history inputs.
The current-screen setting includes visual grounding on ScreenSpot-v2~\cite{cheng2024seeclick,wu2025osatlas} and ScreenSpot-Pro~\cite{li2025screenspotpro} and offline action prediction on AndroidControl~\cite{li2024androidcontrol}.
AgentNetBench~\cite{wang2025opencua} and AITW~\cite{rawles2023aitw} evaluate offline action prediction with screenshot histories.
We further evaluate generalization on three additional benchmarks, OSWorld-G, Multimodal-Mind2Web, and GUI-Odyssey, using the corresponding UI-TARS-1.5-7B current-screen or screenshot-history predictor without further training (Section~\ref{sec:generalization}).

\noindent\textbf{Models And Baselines.}
We use two frozen backbones, UI-TARS-1.5-7B~\cite{qin2025uitars} and OpenCUA-7B~\cite{wang2025opencua}, both based on Qwen2.5-VL~\cite{bai2025qwen25vl}.
For each backbone, we train separate PACE predictors for current-screen and screenshot-history inputs.
Each predictor is reused across benchmarks and retention budgets within its setting.
We compare PACE with SnapKV~\cite{li2024snapkv}, PyramidKV~\cite{cai2024pyramidkv}, VL-Cache~\cite{tu2025vlcache}, GUI-KV~\cite{huang2026guikv}, STaR-KV~\cite{han2026starkv}, and ST-Lite~\cite{zhou2026stlite} at prompt token retention ratios of $\{1,3,5,10\}\%$.
Full Cache uses the same backbone without prompt-cache compression.
Predictor training details are provided in Appendix~\ref{app:training-settings}.

\noindent\textbf{Metrics.}
We report grounding accuracy on ScreenSpot-v2 (six-group macro average) and ScreenSpot-Pro (overall accuracy).
For action prediction, we report step accuracy on AndroidControl, action-matching accuracy on AITW, and the mean official step soft score on AgentNetBench.
All scores are percentages, with higher values indicating better performance.
Dataset protocols, scoring rules, and implementation details are provided in Appendices~\ref{app:experimental-details} and~\ref{app:implementation-details}.

\subsection{Main Results}
\label{sec:main-results}

Table~\ref{tab:main-results} shows that PACE achieves the best compressed performance in all current-screen settings and most screenshot-history settings across both backbones.
On ScreenSpot-v2 and ScreenSpot-Pro, its gains over the strongest baseline are largest at 1\% retention for both backbones, reaching 44.04 and 22.52 percentage points, respectively, with UI-TARS-1.5-7B.
On these two benchmarks, the gaps narrow as higher retention allows the strongest baselines to recover more of the full-cache performance, suggesting that accurate selection is particularly important at low retention ratios.
PACE also achieves higher accuracy with fewer retained prompt tokens.
On ScreenSpot-Pro with UI-TARS-1.5-7B, PACE reaches 38.01\% accuracy at 3\% retention, exceeding the strongest baseline's 37.19\% at 10\% retention.
At 5\% retention, its accuracy rises to 40.35\%, approaching the 42.00\% achieved by Full Cache.
The gains extend to action prediction with screenshot histories.
On AgentNetBench at 3\% retention, UI-TARS-1.5-7B achieves a mean step soft score of 17.31\% with PACE, compared with 2.18\% for the strongest baseline.
On AITW with OpenCUA-7B, PACE leads at 3\%, 5\%, and 10\% retention, although VL-Cache performs better at 1\%.
A qualitative example in Appendix~\ref{app:case-study} compares KV retention and subsequent action generation: PACE exhibits greater attention to the action target during decoding and generates the correct action.

\subsection{Ablation Studies}
\label{sec:ablation}

\noindent\textbf{Supervision Design.}
We examine whether directly applying Joint-KV sensitivity during prefilling is sufficient, and whether localization-focused Joint-KV supervision improves retention beyond supervision based on attention from response queries.
We evaluate UI-TARS-1.5-7B on the complete ScreenSpot-v2 and ScreenSpot-Pro evaluation sets at 1\% and 3\% retention.
Table~\ref{tab:component-ablation} compares a training-free Prefill Joint-KV selector with four learned variants.
The learned variants share the same prefill features, predictor architecture, pairwise ranking loss, training data, and optimization settings, and differ in how they construct teacher importance scores.
Detailed controls are provided in Appendix~\ref{app:ablation-settings}.

\begin{table}[t]
\centering
\caption{Supervision comparisons on UI-TARS-1.5-7B. Grounding accuracy (\%) on ScreenSpot-v2 (SSv2) and ScreenSpot-Pro (SSPro).}
\label{tab:component-ablation}
\footnotesize
\setlength{\tabcolsep}{3pt}
\renewcommand{\arraystretch}{1.0}
\begin{tabular*}{\linewidth}{@{\extracolsep{\fill}}lcccc@{}}
\toprule
\multirow{2}{*}{Variant}
& \multicolumn{2}{c}{1\% retention}
& \multicolumn{2}{c}{3\% retention} \\
\cmidrule(lr){2-3}\cmidrule(lr){4-5}
& \multicolumn{1}{c}{SSv2}
& \multicolumn{1}{c}{SSPro}
& \multicolumn{1}{c}{SSv2}
& \multicolumn{1}{c}{SSPro} \\
\midrule
Prefill Joint-KV & \tablevalue{19.37} & \tablevalue{7.21} & \tablevalue{55.62} & \tablevalue{18.34} \\
\midrule
w/o LFS \& Joint-KV & \tablevalue{37.11} & \tablevalue{18.72} & \tablevalue{77.14} & \tablevalue{33.21} \\
w/o LFS & \tablevalue{49.73} & \tablevalue{24.79} & \tablevalue{84.09} & \tablevalue{36.75} \\
w/o Joint-KV & \tablevalue{55.88} & \tablevalue{25.43} & \tablevalue{83.46} & \tablevalue{36.56} \\
\midrule
\pacehighlightrow
\textbf{PACE}
& \tablevalue{\textbf{61.44}} & \tablevalue{\textbf{29.29}}
& \tablevalue{\textbf{85.52}} & \tablevalue{\textbf{38.01}} \\
\bottomrule
\end{tabular*}
\end{table}

To examine the benefit of learning from response queries without coordinate weighting, we compare Prefill Joint-KV with the variant without LFS.
Both use Joint-KV sensitivity, but the former directly selects entries using scores from prefill queries, whereas the latter trains the predictor on rankings derived from response queries.
At 1\% retention, the latter achieves 49.73\% and 24.79\% accuracy on ScreenSpot-v2 and ScreenSpot-Pro, compared with 19.37\% and 7.21\% for Prefill Joint-KV.
The same trend holds at 3\% retention.
These results support learning a prefill retention policy from full-cache responses even without LFS, consistent with the prefill--generation mismatch observed in Figure~\ref{fig:motivation}(b).

The variant without LFS and Joint-KV uses attention weights from response queries as teacher importance scores, providing an attention-supervised control~\cite{dong2026foresightkv}.
At 1\% retention, it achieves 37.11\% and 18.72\% accuracy, compared with 61.44\% and 29.29\% for PACE.
PACE also improves accuracy by 8.38 and 4.81 percentage points at 3\% retention.
With the predictor and training procedure fixed, these gains show the benefit of localization-focused Joint-KV supervision over attention supervision.
The single-component ablations further separate query weighting from the importance criterion.
Removing LFS averages coordinate queries and other action queries together while retaining the action--reasoning weights; removing Joint-KV replaces sensitivity with attention weights when constructing teacher importance scores.
With Joint-KV fixed, adding LFS improves accuracy on ScreenSpot-v2 and ScreenSpot-Pro by 11.72 and 4.49 percentage points at 1\% retention, respectively.
With LFS fixed, replacing attention weights with Joint-KV sensitivity improves accuracy by 5.57 and 3.86 points.
Both components also improve results at 3\% retention.
These results support both emphasizing coordinate queries and using Joint-KV sensitivity rather than attention weights alone when constructing supervision.

\noindent\textbf{Recency-Guided Visual Allocation.}
We compare PACE with and without the recency prior on AgentNetBench using the same UI-TARS-1.5-7B screenshot-history predictor and recorded trajectories.
Reranking preserves the selected text and total visual budget.
Each variant maintains its own generated-response history.
Table~\ref{tab:history-ablation} shows improvements at all four retention ratios, including an increase from 14.15\% to 19.13\% in step soft score at 5\% retention.
These gains support using screenshot age to favor current and recent evidence when allocating the visual cache.
Further settings appear in Appendix~\ref{app:ablation-settings}.
\begin{table}[t]
\centering
\caption{Recency ablation on AgentNetBench (UI-TARS-1.5-7B; step soft score, \%). Columns indicate prompt token retention.}
\label{tab:history-ablation}
\footnotesize
\setlength{\tabcolsep}{3pt}
\renewcommand{\arraystretch}{1.0}
\begin{tabular*}{\linewidth}{@{\extracolsep{\fill}}lcccc@{}}
\toprule
Variant
& \multicolumn{1}{c}{1\%}
& \multicolumn{1}{c}{3\%}
& \multicolumn{1}{c}{5\%}
& \multicolumn{1}{c}{10\%} \\
\midrule
w/o recency & \tablevalue{5.50} & \tablevalue{15.74} & \tablevalue{14.15} & \tablevalue{19.03} \\
\midrule
\pacehighlightrow
\textbf{PACE} & \tablevalue{\textbf{7.22}} & \tablevalue{\textbf{17.31}} & \tablevalue{\textbf{19.13}} & \tablevalue{\textbf{20.72}} \\
\bottomrule
\end{tabular*}
\end{table}
Paired bootstrap confidence intervals for the LFS, Joint-KV, and recency ablations at 1\% and 3\% retention are reported in Appendix~\ref{app:ablation-significance}.
Further parameter analyses support emphasizing coordinate queries while retaining supervision from other action queries, and favoring current and recent screenshots when allocating the visual cache.
Detailed results are provided in Appendix~\ref{app:parameter-sensitivity}.

\subsection{Cross-Dataset Generalization}
\label{sec:generalization}

We reuse the UI-TARS-1.5-7B predictors from the main experiments at all retention ratios without further training: the current-screen predictor on OSWorld-G and Multimodal-Mind2Web, and the screenshot-history predictor on GUI-Odyssey.
No data from these benchmarks, including their training splits where available, are used to train the predictors.
OSWorld-G~\cite{xie2025osworldg} evaluates desktop grounding across text matching, element recognition, layout understanding, and fine-grained manipulation, including cases requiring refusal.
We evaluate all 564 examples with their original instructions, testing whether the retained context supports interface understanding and precise localization.
Multimodal-Mind2Web~\cite{deng2023mind2web,zheng2024seeact} evaluates web action prediction on cross-task, cross-website, and cross-domain test splits.
We evaluate all 6,370 usable test steps.
Across varied page layouts, success requires both correct target localization and the correct operation, including required text or option values, making this a demanding test of KV retention.
GUI-Odyssey~\cite{lu2025guiodyssey} evaluates mobile action prediction with screenshot histories on 100 sampled complete test trajectories containing 1,598 steps.
We report the official action matching score (AMS), averaged equally across six task categories.
All methods share evaluation samples and task-specific inference settings within each benchmark; detailed protocols appear in Appendix~\ref{app:generalization-settings}.
\begin{table}[t]
\centering
\caption{Generalization with UI-TARS-1.5-7B (\%), without further predictor training. Metrics are success rate in (a), step accuracy in (b), and AMS in (c). Among compressed methods, best scores are bold and second best are underlined.}
\label{tab:generalization}
\footnotesize
\setlength{\tabcolsep}{4pt}
\renewcommand{\arraystretch}{1.0}
\begin{tabular*}{\linewidth}{@{\extracolsep{\fill}}lccccc@{}}
\toprule
\multirow{2}{*}{Method} & \multicolumn{4}{c}{Retention}
& \multirow{2}{*}{\textcolor{paceblue}{Full Cache}} \\
\cmidrule(lr){2-5}
& \multicolumn{1}{c}{1\%}
& \multicolumn{1}{c}{3\%}
& \multicolumn{1}{c}{5\%}
& \multicolumn{1}{c}{10\%} & \\
\midrule
\multicolumn{6}{c}{\textit{(a) OSWorld-G -- Current-screen}} \\
\midrule
SnapKV & \tablevalue{\underline{1.95}} & \tablevalue{19.33} & \tablevalue{27.84} & \tablevalue{43.62} & \tablevalue{\textcolor{paceblue}{53.01}} \\
GUI-KV & \tablevalue{\underline{1.95}} & \tablevalue{\underline{20.74}} & \tablevalue{\underline{29.08}} & \tablevalue{43.09} & \tablevalue{\textcolor{paceblue}{53.01}} \\
STaR-KV & \tablevalue{0.35} & \tablevalue{8.87} & \tablevalue{24.47} & \tablevalue{\underline{45.04}} & \tablevalue{\textcolor{paceblue}{53.01}} \\
ST-Lite & \tablevalue{\underline{1.95}} & \tablevalue{20.57} & \tablevalue{28.90} & \tablevalue{42.55} & \tablevalue{\textcolor{paceblue}{53.01}} \\
\midrule
\pacehighlightrow
\textbf{PACE} & \tablevalue{\textbf{28.72}} & \tablevalue{\textbf{44.33}}
& \tablevalue{\textbf{48.23}} & \tablevalue{\textbf{51.60}} & \tablevalue{\textcolor{paceblue}{53.01}} \\
\midrule
\multicolumn{6}{c}{\textit{(b) Multimodal-Mind2Web -- Current-screen}} \\
\midrule
SnapKV & \tablevalue{0.52} & \tablevalue{0.80} & \tablevalue{1.82} & \tablevalue{5.29} & \tablevalue{\textcolor{paceblue}{20.77}} \\
GUI-KV & \tablevalue{\underline{0.59}} & \tablevalue{\underline{0.98}} & \tablevalue{1.87} & \tablevalue{5.81} & \tablevalue{\textcolor{paceblue}{20.77}} \\
STaR-KV & \tablevalue{0.45} & \tablevalue{0.49} & \tablevalue{0.69} & \tablevalue{1.47} & \tablevalue{\textcolor{paceblue}{20.77}} \\
ST-Lite & \tablevalue{0.46} & \tablevalue{0.86} & \tablevalue{\underline{1.99}} & \tablevalue{\underline{5.89}} & \tablevalue{\textcolor{paceblue}{20.77}} \\
\midrule
\pacehighlightrow
\textbf{PACE} & \tablevalue{\textbf{0.76}} & \tablevalue{\textbf{3.15}} & \tablevalue{\textbf{5.32}} & \tablevalue{\textbf{8.86}} & \tablevalue{\textcolor{paceblue}{20.77}} \\
\midrule
\multicolumn{6}{c}{\textit{(c) GUI-Odyssey -- Screenshot-history}} \\
\midrule
SnapKV & \tablevalue{\underline{7.41}} & \tablevalue{\underline{7.90}} & \tablevalue{9.68} & \tablevalue{11.42} & \tablevalue{\textcolor{paceblue}{20.72}} \\
GUI-KV & \tablevalue{6.06} & \tablevalue{7.41} & \tablevalue{\underline{10.25}} & \tablevalue{\underline{16.44}} & \tablevalue{\textcolor{paceblue}{20.72}} \\
STaR-KV & \tablevalue{5.67} & \tablevalue{6.54} & \tablevalue{7.07} & \tablevalue{12.02} & \tablevalue{\textcolor{paceblue}{20.72}} \\
ST-Lite & \tablevalue{6.64} & \tablevalue{7.64} & \tablevalue{9.69} & \tablevalue{13.35} & \tablevalue{\textcolor{paceblue}{20.72}} \\
\midrule
\pacehighlightrow
\textbf{PACE} & \tablevalue{\textbf{10.50}} & \tablevalue{\textbf{16.41}} & \tablevalue{\textbf{19.91}} & \tablevalue{\textbf{23.22}} & \tablevalue{\textcolor{paceblue}{20.72}} \\
\bottomrule
\end{tabular*}
\end{table}
PACE outperforms all four baselines on all three benchmarks at every evaluated retention ratio (Table~\ref{tab:generalization}).
On OSWorld-G, its 48.23\% success rate at 5\% retention exceeds the strongest baseline's 45.04\% at 10\%, showing that its advantage at smaller cache budgets extends to desktop grounding.
On Multimodal-Mind2Web, PACE achieves 5.32\% step accuracy at 5\% retention, compared with 1.99\% for the strongest baseline.
On GUI-Odyssey, PACE achieves 19.91\% AMS at 5\% retention, compared with 10.25\% for the strongest baseline and 20.72\% for Full Cache.
Together, these results show that the learned retention policies transfer to additional desktop, web, and mobile tasks with both current-screen and screenshot-history inputs, without further predictor training on these benchmarks.

\subsection{Efficiency Analysis}
\label{sec:efficiency}

\noindent\textbf{Decoding Efficiency.}
We compare PACE with Full Cache and the baseline implementations used in the main experiments on UI-TARS-1.5-7B.
We use one NVIDIA L40 per run, three fixed AgentNetBench inputs with five screenshots each, batch size eight, and 128 generated tokens per request.
SnapKV is measured on a separate L40 with the same settings.
Compressed methods retain 5\% of prompt tokens.
Table~\ref{tab:efficiency} reports mean time per output token (TPOT) and maximum decode peak memory across three measured runs per method, one for each input.
Measurement details and results at additional batch sizes appear in Appendix~\ref{app:efficiency-settings}.
\begin{table}[t]
\centering
\caption{Decoding efficiency on UI-TARS-1.5-7B (L40, batch size 8). Best in bold; second best underlined.}
\label{tab:efficiency}
\footnotesize
\setlength{\tabcolsep}{3pt}
\renewcommand{\arraystretch}{1.0}
\begin{tabular*}{\linewidth}{@{\extracolsep{\fill}}lcc@{}}
\toprule
\multirow{2}{*}{Method}
& \multicolumn{1}{c}{TPOT$\downarrow$}
& \multicolumn{1}{c}{Decode Peak$\downarrow$} \\
& \multicolumn{1}{c}{(ms/token)}
& \multicolumn{1}{c}{(GiB)} \\
\midrule
Full Cache & \tablevalue{43.15} & \tablevalue[2.75em]{20.473} \\
\midrule
SnapKV & \tablevalue{31.61} & \tablevalue[2.75em]{18.133} \\
GUI-KV & \tablevalue{38.71} & \tablevalue[2.75em]{18.133} \\
ST-Lite & \tablevalue{31.29} & \tablevalue[2.75em]{18.133} \\
\midrule
STaR-KV & \tablevalue{26.06} & \tablevalue[2.75em]{\underline{16.575}} \\
GUI-KV-4head-mean & \tablevalue{\underline{25.83}} & \tablevalue[2.75em]{\textbf{16.574}} \\
\pacehighlightrow
\textbf{PACE} & \tablevalue{\textbf{25.69}} & \tablevalue[2.75em]{\underline{16.575}} \\
\bottomrule
\end{tabular*}
\end{table}
PACE reduces TPOT by 40.5\% and decode peak memory by 19.0\% relative to Full Cache.
It also achieves lower decoding latency and memory usage than the evaluated implementations of SnapKV, GUI-KV, and ST-Lite.
End-to-end generation time and peak memory are also lower than those of Full Cache (Appendix~\ref{app:efficiency-settings}).
Cache representation contributes to these differences: these three implementations select entries separately for 28 query heads, storing seven times as many prompt KV entries as PACE and STaR-KV's four-head caches at the same per-head token budget.

\begin{figure}[t]
    \centering
    \includegraphics[width=\columnwidth,alt={Accuracy versus retention ratio for expanded and four-head cache implementations and PACE on ScreenSpot-v2 and AndroidControl.}]{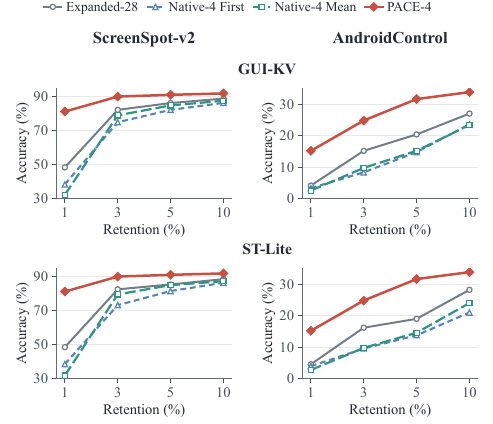}
    \caption{Accuracy of expanded and four-head cache implementations on OpenCUA-7B. Columns: ScreenSpot-v2 and AndroidControl; rows: GUI-KV and ST-Lite. Per-head retention budgets are matched.}
    \label{fig:cache-head-comparison}
\end{figure}

\noindent\looseness=-1 \textbf{Four-Head Implementations.}
To examine this effect, we adapt GUI-KV and ST-Lite to share retained positions within each group of query heads sharing a KV head.
Native-4 First keeps the first query head's selection; Native-4 Mean averages the final token scores within each group before selection.
Both match PACE's four stored KV heads and per-head token budget.
On UI-TARS-1.5-7B, GUI-KV-4head-mean reduces TPOT from 38.71 to 25.83 ms/token and decode peak memory from 18.133 to 16.574 GiB (Table~\ref{tab:efficiency}).
PACE records slightly lower TPOT than this adaptation and STaR-KV, with comparable decode peak memory.
Sharing retained positions also changes the evidence available during decoding.
We evaluate both adaptations on OpenCUA-7B using all 1,272 ScreenSpot-v2 examples and 500 AndroidControl steps.
Figure~\ref{fig:cache-head-comparison} compares them with the original Expanded-28 implementations and PACE.
Settings appear in Appendix~\ref{app:native-head-comparison}.
First and Mean both reduce accuracy relative to Expanded-28 at every tested budget on both benchmarks; PACE outperforms all three implementations.
On AndroidControl at 5\% retention, GUI-KV achieves 20.40\% step accuracy with Expanded-28 and 15.20\% with Mean, compared with 31.60\% for PACE at the same retention ratio.
\enlargethispage{\baselineskip}
\section{Conclusion}
\label{sec:conclusion}

We introduced PACE for KV cache compression in GUI agents.
Motivated by the mismatch between prefill and generation attention in GUI tasks, PACE learns a prefill importance predictor from full-cache responses using localization-focused Joint-KV supervision to preserve information needed for action generation.
A recency prior guides visual allocation for screenshot histories.
Experiments on five GUI benchmarks and two backbones show gains at low prompt token retention ratios and generalization to additional benchmarks, with lower decoding latency and decode peak memory than Full Cache.

\clearpage
{\small
  \bibliographystyle{ieeenat_fullname}
  \bibliography{references}
}
\clearpage
\appendix
\section*{Appendix}

\section{Datasets and evaluation protocols}
\label{sec:appendix}
\label{app:experimental-details}

\subsection{Training data and separation}
\label{app:training-separation}

Each backbone has separate current-screen and screenshot-history predictors, trained on the same two pools across backbones.
The current-screen pool contains 9,000 examples: 3,000 steps from the official AndroidControl~\cite{li2024androidcontrol} training split, 3,000 grounding examples from OS-Atlas~\cite{wu2025osatlas}, and 3,000 from GroundCUA~\cite{feizi2026groundcua}.
ScreenSpot-v2 and ScreenSpot-Pro are used only for evaluation.
The screenshot-history pool contains 6,036 examples: 3,017 AgentNet~\cite{wang2025opencua} steps and 3,019 AITW~\cite{rawles2023aitw} steps from their training splits, each with strictly preceding history.
Both history predictors are trained from scratch.

Training and evaluation use disjoint trajectories, so steps from the same interaction sequence do not appear in both sets.
We also check training screenshots against the main and generalization evaluation sets, including historical frames, and remove overlapping training examples.
After filtering, the final training data share no identical screenshots with the evaluation data.

\subsection{Main benchmarks}
\label{app:benchmark-protocols}
\label{app:scoring-details}

\noindent\textbf{Current-screen evaluation.}
ScreenSpot-v2 and ScreenSpot-Pro use all 1,272 and 1,581 examples, respectively, with a click counted as correct inside the annotated box.
ScreenSpot-v2 reports the macro average over six groups: text and icon targets in mobile, desktop, and web interfaces. ScreenSpot-Pro reports overall accuracy.
AndroidControl uses the 500-step subset released with GUI-KV and high-level instructions; step accuracy requires matching the action type and arguments.
Inputs contain the current screenshot and past action text where specified by the benchmark protocol.

\noindent\textbf{Screenshot-history evaluation.}
AgentNetBench contains 100 recorded trajectories with 1,208 steps; we report the mean official step soft score.
For AITW, we sample 114 complete trajectories (1,002 steps) with seed 42 from our test-derived evaluation pool, approximately balancing the general, Google Apps, install, and web-shopping categories, and report action-matching accuracy.
Both benchmarks include the current screenshot and up to four preceding screenshots.
AgentNetBench uses up to ten previous model responses, while AITW uses up to sixteen annotated past actions.
On AITW, all methods use the same action parser for a given backbone, and predictions that cannot be parsed receive zero credit.

\subsection{Generalization benchmarks}
\label{app:generalization-settings}

We reuse the UI-TARS-1.5-7B predictors from the main experiments, using the current-screen predictor on OSWorld-G and Multimodal-Mind2Web and the screenshot-history predictor on GUI-Odyssey.
Neither predictor was trained on data from these three benchmarks.

\noindent\textbf{OSWorld-G.}
We evaluate all 564 examples using the original instruction and screenshot for each.
Success requires a predicted point inside the target region for grounding instructions or a correct refusal for infeasible instructions.
We report the success rate over all examples.

\noindent\textbf{Multimodal-Mind2Web.}
We evaluate all 1,004 usable test trajectories (6,370 steps) across the cross-task, cross-website, and cross-domain splits.
The model sees one screenshot block at a time and can scroll to find the target, with up to five attempts per step.
A step is correct if the model locates the target in the displayed block and predicts the correct operation and any required arguments.
We average trajectory-level step accuracies within each split, then average the three split scores equally.

\noindent\textbf{GUI-Odyssey.}
We sample 100 complete trajectories (1,598 steps) from the Test-Random split.
At each step, the model predicts the next action from the task instruction, the current screenshot, and up to four preceding screenshots with their corresponding actions.
We report the action matching score (AMS), the unweighted mean of step accuracies across the six task categories.

\section{Implementation details}
\label{app:implementation-details}

\subsection{Predictor training}
\label{app:training-settings}

\noindent\textbf{Predictor features and architecture.}
For prompt entry $i$, $\boldsymbol{\phi}_i^{(w)}\in\mathbb{R}^{w}$ records attention features from the final $w\in\{1,4,8\}$ prefill queries.
Each feature is the attention weight averaged over the $G$ query heads sharing its KV head, clamped below at $10^{-12}$, and transformed by taking its logarithm divided by 10.
Concatenating the windows gives
\begin{equation}
\boldsymbol{\phi}_i
 = [\boldsymbol{\phi}_i^{(1)};
    \boldsymbol{\phi}_i^{(4)};\boldsymbol{\phi}_i^{(8)}].
\label{eq:attention-signature}
\end{equation}
These 13 features form \emph{Recent Attn} in Figure~\ref{fig:framework}.
Both backbones use $d_k=128$, giving $2d_k+13=269$ inputs after concatenation with the key and value.
Each layer and KV head has a two-layer MLP with hidden dimension 16 and GELU; only these predictors are trained.

\noindent\textbf{Teacher responses and query groups.}
Each frozen backbone generates teacher responses with greedy decoding and the full KV cache.
UI-TARS current-screen training caches these responses and intermediate representations; the other training settings compute teacher importance scores during training.
We set $\lambda=0.9$.
When both action and reasoning queries are available, we set $\eta=0.75$, assigning weights of 0.75 and 0.25 to the action and reasoning components, respectively.
Without reasoning queries, the teacher importance score consists entirely of the action component.

Response tokens are associated with the preceding query, including the last prefill query for the first response token.
We identify numeric coordinate spans in actions generated by the teacher and assign queries predicting tokens that overlap these spans to $\mathcal{Q}_{\mathrm{coord}}$.
The remaining action queries form $\mathcal{Q}_{\mathrm{other}}$.
Preceding reasoning is uniformly subsampled to at most 32 queries.
Grounding examples have no separate reasoning term.
Tokens adding no decoded text, including EOS, are excluded.
If either action group is empty, we average sensitivity over all action queries.
Without a parsed action, we average over available response queries.

\noindent\textbf{Optimization.}
We train each predictor for one epoch in FP32 using AdamW~\cite{loshchilov2019adamw} with an effective batch size of 8, a learning rate of $10^{-3}$, and weight decay of 0.01.
We use a cosine learning rate schedule with 30 warm-up updates and clip the gradient norm at 1.0.

\noindent\textbf{Ranking pairs.}
For each example, layer, and KV head, we sample half the pairs uniformly from rankable prompt positions. For the other half, we draw one position from each side of a sampled retention cutoff in the teacher ranking.
Pairs with nearly equal teacher scores are excluded from the ranking loss (Eq.~\ref{eq:ranking-loss}).

\subsection{Inference and baselines}
\label{app:compression-details}

\noindent\textbf{Inputs and decoding.}
Accuracy evaluation uses BF16, FlashAttention~2~\cite{dao2024flashattention2}, batch size one, and greedy decoding with frozen backbones.
Methods share prompt templates and action parsers for each backbone and benchmark, following GUI-KV's current-screen evaluation pipeline.
ScreenSpot-v2 scoring uses at most the first 200 response tokens.
Current-screen image processors use at most $16{,}384\times28^2$ pixels, with minima of $100\times28^2$ for UI-TARS and $4\times28^2$ for OpenCUA.

\noindent\textbf{Compression.}
We compress the prompt KV cache once per layer before decoding and retain all newly generated KV entries throughout decoding.
Full Cache uses the same backbone without compression.
Retention ratios count textual and visual prompt positions per head.
PyramidKV's layer-dependent allocation and VL-Cache's Algorithm~1 budget rule can yield realized retention different from the nominal ratio.
Actual cache bytes also depend on the stored-head count.

For the base selection with budget $B\geq2$, PACE retains the final $w_{\mathrm{r}}=\max(1,\min(8,B-2))$ prompt positions and selects the $B-w_{\mathrm{r}}$ highest-scoring entries from all remaining positions $\mathcal{I}=\{1,\ldots,N-w_{\mathrm{r}}\}$.
The protected window is shortened when the budget is small, while all unprotected positions remain eligible for selection.
Attention features use the final 1, 4, and 8 prefill queries regardless of the protected window length.
For screenshot histories, $\gamma=0.5$, screenshot age is measured in interaction steps, and the score standard deviation is floored at $10^{-6}$.
Selection preserves prompt order and positional encodings.
The first response token is predicted from full-prefill logits, and subsequent decoding uses the compressed cache with the backbone's positional state preserved.

\noindent\textbf{Implementation sources.}
Our evaluation code for SnapKV~\cite{li2024snapkv}, PyramidKV~\cite{cai2024pyramidkv}, VL-Cache~\cite{tu2025vlcache}, and GUI-KV~\cite{huang2026guikv} is built on the public GUI-KV project.
We integrate the authors' released implementations of ST-Lite~\cite{zhou2026stlite} and STaR-KV~\cite{han2026starkv} into the same evaluation pipeline.

\noindent\textbf{Baseline configuration.}
Current-screen SnapKV, PyramidKV, GUI-KV, and ST-Lite use up to eight observation queries and average pooling with kernel size five, shortening the protected window when necessary to fit the budget.
GUI-KV uses saliency weight $\alpha_{\text{GUI-KV}}=2$ and temperature 3.5; ST-Lite uses its released selector.
Both store 28 heads for OpenCUA in the main comparisons.
STaR-KV stores four KV heads with group-mean GQA scores, MI weight 0.5, exponential TEM ($\delta_{\mathrm{STaR}}=0.2$, $\rho_{\mathrm{STaR}}=0.9$), and exact SFR weight 0.3.
Its protected window counts toward the budget, and MI/TEM state is reset between trajectories.

\subsection{Controlled comparisons}
\label{app:ablation-settings}

\noindent\textbf{Supervision.}
The four learned UI-TARS-1.5-7B variants in Table~\ref{tab:component-ablation} share features, architecture, ranking loss, training data and responses, initialization, data order, and optimization.
Removing Joint-KV replaces sensitivity with attention weights; removing LFS averages all action queries while keeping the action--reasoning weights.
All variants compress the prompt KV cache once before decoding.
All variants use matched sample IDs and tokenized inputs on the full ScreenSpot-v2 and ScreenSpot-Pro sets at 1\% and 3\% retention.
Gains are computed from unrounded scores.

\noindent\textbf{Recency-guided visual allocation.}
Both variants in Table~\ref{tab:history-ablation} use the same UI-TARS-1.5-7B screenshot-history checkpoint on all 100 AgentNetBench trajectories (1,208 steps), maintaining their own response histories.
The control uses predicted scores directly; PACE applies the recency prior with $\gamma=0.5$, keeping selected text and the visual budget fixed.

\subsection{Four-head implementations}
\label{app:native-head-comparison}

Figure~\ref{fig:cache-head-comparison} uses OpenCUA-7B on all 1,272 ScreenSpot-v2 examples and 500 AndroidControl steps.
Both adaptations preserve baseline attention pooling and spatial saliency.
Native-4 First keeps the first query head's selection in each group of seven; Native-4 Mean averages final token scores in FP32 within each group before Top-$K$ selection.
Prompts, parsers, per-head budgets, protected windows, and positional indices match the expanded baseline.
PACE uses its main checkpoints.

\section{Motivation analysis}
\label{app:analysis-details}
\label{app:motivation-settings}

Figure~\ref{fig:motivation} uses UI-TARS-1.5-7B.
Quantitative analyses replay complete full-cache responses without filtering for correctness.

\noindent\textbf{Attention visualization (a).}
The instruction is excerpted from the task, and the action label summarizes the predicted click.
Both heatmaps share within-image normalization, color scale, and opacity mapping.
Cyan boxes mark the smallest accessibility-tree region containing the annotated click.

\noindent\textbf{KV ranking overlap (b).}
We use all complete responses: 499 AndroidControl, 1,272 ScreenSpot-v2, and 1,581 ScreenSpot-Pro examples, excluding one AndroidControl response that reaches the generation limit.
We rank prompt entries by mean attention over the final eight prefill queries or all response queries.
Overlap is the Top-$K$ intersection divided by $K$, counting textual and visual positions but excluding the shared protected window.
We average over layers and KV heads within each example, then across examples.

\noindent\textbf{Target attention enrichment (c).}
Of the 499 complete AndroidControl responses, 242 have valid target boxes and coordinate queries.
Tukey's outer fence, $Q_3+3(Q_3-Q_1)$, on the first 50 eligible examples sets a fixed target-area cutoff of approximately 7.97\%, leaving 208 examples for all comparisons.
We split the 28 decoder layers into four consecutive groups and compare the final eight prefill queries, all response queries, and coordinate queries.
Within each example and layer group, attention masses are pooled across layers, KV heads, and the relevant queries.
Enrichment divides the target's share of image attention by its share of image area. A value of one means that the target receives attention in proportion to its area.
We then average across examples.

\section{Additional experiments}
\label{app:additional-experiments}

\subsection{Statistical analysis of ablations}
\label{app:ablation-significance}

Table~\ref{tab:ablation-significance} reports confidence intervals for the component gains at 1\% and 3\% retention, using the existing greedy predictions from fixed UI-TARS-1.5-7B checkpoints.
We draw 5,000 paired bootstrap resamples and use the 2.5th and 97.5th percentiles of the score differences.
For ScreenSpot-v2 (SSv2), we resample 730 screenshots within the mobile, desktop, and web domains, retaining all tasks for each screenshot and recomputing the six-group macro average.
For ScreenSpot-Pro (SSPro), we resample the 1,581 evaluation examples.
For AgentNetBench, we resample the 100 complete trajectories and recompute the mean step soft score, preserving dependence among steps within each trajectory.

\begin{table}[t]
\centering
\caption{Component gains on UI-TARS-1.5-7B. $\Delta$: PACE minus the control (pp). $\dagger$: the pointwise 95\% CI excludes zero.}
\label{tab:ablation-significance}
\begingroup
\footnotesize
\setlength{\tabcolsep}{2pt}
\renewcommand{\arraystretch}{1.0}
\begin{tabular*}{\linewidth}{@{\extracolsep{\fill}}cllrc@{}}
\toprule
Retention & Dataset & Control & $\Delta$ & 95\% CI \\
\midrule
\multirow{5}{*}{1\%}
& \multirow{2}{*}{SSv2} & w/o LFS & $+11.72^{\dagger}$ & $[+9.29,+14.14]$ \\
& & w/o Joint-KV & $+5.57^{\dagger}$ & $[+3.09,+8.00]$ \\
& \multirow{2}{*}{SSPro} & w/o LFS & $+4.49^{\dagger}$ & $[+2.97,+6.07]$ \\
& & w/o Joint-KV & $+3.86^{\dagger}$ & $[+2.28,+5.44]$ \\
& AgentNetBench & w/o recency & $+1.72^{\dagger}$ & $[+0.14,+3.28]$ \\
\midrule
\multirow{5}{*}{3\%}
& \multirow{2}{*}{SSv2} & w/o LFS & $+1.43^{\phantom{\dagger}}$ & $[-0.10,+2.94]$ \\
& & w/o Joint-KV & $+2.06^{\dagger}$ & $[+0.64,+3.48]$ \\
& \multirow{2}{*}{SSPro} & w/o LFS & $+1.27^{\dagger}$ & $[+0.13,+2.47]$ \\
& & w/o Joint-KV & $+1.45^{\dagger}$ & $[+0.32,+2.59]$ \\
& AgentNetBench & w/o recency & $+1.58^{\phantom{\dagger}}$ & $[-0.62,+3.64]$ \\
\bottomrule
\end{tabular*}
\endgroup
\end{table}

At 1\% retention, all five intervals lie above zero.
At 3\%, the intervals for LFS on ScreenSpot-v2 and recency on AgentNetBench include zero; the other three remain above zero.

\subsection{Parameter sensitivity}
\label{app:parameter-sensitivity}

\begin{figure*}[t]
    \centering
    \includegraphics[width=\textwidth,alt={Sensitivity of accuracy to coordinate weight and sensitivity of AgentNetBench soft score to the recency factor.}]{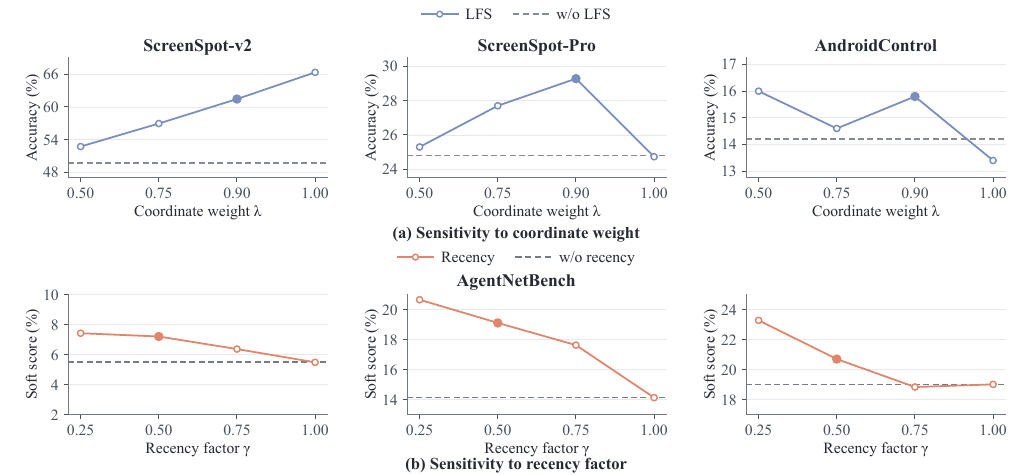}
    \caption{Parameter sensitivity on UI-TARS-1.5-7B. (a) Coordinate weight at 1\% retention. (b) Recency factor on AgentNetBench at 1\%, 5\%, and 10\% retention, from left to right. Dashed lines show w/o LFS and w/o recency; filled markers indicate the defaults $\lambda=0.9$ and $\gamma=0.5$. Tested parameter settings are equally spaced on the horizontal axes.}
    \label{fig:parameter-sensitivity}
\end{figure*}

We vary the coordinate weight $\lambda$ and recency factor $\gamma$ on UI-TARS-1.5-7B, holding other settings fixed (Figure~\ref{fig:parameter-sensitivity}).

\noindent\textbf{Coordinate weight.}
We retrain predictors with $\lambda\in\{0.5,0.75,0.9,1.0\}$ and evaluate at 1\% retention on the ScreenSpot-v2, ScreenSpot-Pro, and AndroidControl evaluation sets described in Appendix~\ref{app:benchmark-protocols}.
Action--reasoning weights stay fixed. At $\lambda=1$, actions with coordinate queries use only those queries for the action component. The w/o LFS control averages all action queries.
The default $\lambda=0.9$ exceeds w/o LFS on all three benchmarks.
Raising $\lambda$ from 0.9 to 1 increases accuracy from 61.44\% to 66.34\% on ScreenSpot-v2, but lowers it from 29.29\% to 24.73\% on ScreenSpot-Pro and from 15.80\% to 13.40\% on AndroidControl.

\noindent\textbf{Recency factor.}
We test $\gamma\in\{0.25,0.5,0.75,1.0\}$ on all 1,208 AgentNetBench steps at 1\%, 5\%, and 10\% retention, using the same predictor and holding selected text and visual budget fixed.
Each setting maintains its own response history; $\gamma=1$ is the w/o recency control.
The default $\gamma=0.5$ improves step soft scores by 1.72, 4.98, and 1.69 percentage points over this control, respectively.
A stronger penalty ($\gamma=0.25$) improves all three further, supporting allocation toward current and recent screenshots.

\subsection{Inference efficiency}
\label{app:efficiency-settings}

\noindent\textbf{Workload and configuration.}
Table~\ref{tab:efficiency-batches} reports decoding and end-to-end efficiency at batch sizes one, four, and eight.
Each run uses one NVIDIA L40 with UI-TARS-1.5-7B in BF16, PyTorch 2.7.0+cu126, Transformers 4.54.0.dev0, and FlashAttention 2.8.3.post1.

\begin{table*}[t]
\centering
    \caption{Inference efficiency on AgentNetBench with five screenshots (UI-TARS-1.5-7B, L40). Compressed methods retain 5\%. Peak Memory covers the complete generation. Within each batch size, bold and underlined values rank first and second at the displayed precision.}
\label{tab:efficiency-batches}
\begingroup
\footnotesize
\setlength{\tabcolsep}{3pt}
\renewcommand{\arraystretch}{1.0}
\begin{tabular*}{\textwidth}{@{\extracolsep{\fill}}clcccc@{}}
\toprule
\multirow{2}{*}{Batch} & \multirow{2}{*}{Method} & TPOT$\downarrow$ & Decode Peak$\downarrow$ & Total Time$\downarrow$ & Peak Memory$\downarrow$ \\
& & (ms/token) & (GiB) & (s) & (GiB) \\
\midrule
\multirow{7}{*}{1} & Full Cache & \tablevalue{25.61} & \tablevalue[2.75em]{16.081} & \tablevalue{5.29} & \tablevalue[2.75em]{17.378} \\
 & SnapKV & \tablevalue{25.09} & \tablevalue[2.75em]{15.788} & \tablevalue{\underline{5.15}} & \tablevalue[2.75em]{17.050} \\
 & GUI-KV & \tablevalue{24.49} & \tablevalue[2.75em]{15.788} & \tablevalue{5.61} & \tablevalue[2.75em]{17.050} \\
 & ST-Lite & \tablevalue{24.50} & \tablevalue[2.75em]{15.788} & \tablevalue{5.16} & \tablevalue[2.75em]{17.050} \\
 & STaR-KV & \tablevalue{23.96} & \tablevalue[2.75em]{\underline{15.596}} & \tablevalue{6.22} & \tablevalue[2.75em]{\underline{16.896}} \\
 & GUI-KV-4head-mean & \tablevalue{\textbf{23.60}} & \tablevalue[2.75em]{\textbf{15.595}} & \tablevalue{5.50} & \tablevalue[2.75em]{\textbf{16.895}} \\
\pacehighlightrow
 & \textbf{PACE} & \tablevalue{\underline{23.62}} & \tablevalue[2.75em]{\underline{15.596}} & \tablevalue{\textbf{5.08}} & \tablevalue[2.75em]{16.897} \\
\midrule
\multirow{7}{*}{4} & Full Cache & \tablevalue{33.25} & \tablevalue[2.75em]{17.963} & \tablevalue{12.39} & \tablevalue[2.75em]{23.151} \\
 & SnapKV & \tablevalue{28.30} & \tablevalue[2.75em]{16.793} & \tablevalue{\underline{11.64}} & \tablevalue[2.75em]{21.839} \\
 & GUI-KV & \tablevalue{28.45} & \tablevalue[2.75em]{16.793} & \tablevalue{14.30} & \tablevalue[2.75em]{21.839} \\
 & ST-Lite & \tablevalue{28.22} & \tablevalue[2.75em]{16.793} & \tablevalue{11.89} & \tablevalue[2.75em]{21.839} \\
 & STaR-KV & \tablevalue{26.05} & \tablevalue[2.75em]{\underline{16.016}} & \tablevalue{16.84} & \tablevalue[2.75em]{\underline{21.221}} \\
 & GUI-KV-4head-mean & \tablevalue{\underline{25.40}} & \tablevalue[2.75em]{\textbf{16.014}} & \tablevalue{13.94} & \tablevalue[2.75em]{\textbf{21.219}} \\
\pacehighlightrow
 & \textbf{PACE} & \tablevalue{\textbf{25.35}} & \tablevalue[2.75em]{\underline{16.016}} & \tablevalue{\textbf{11.53}} & \tablevalue[2.75em]{\underline{21.221}} \\
\midrule
\multirow{7}{*}{8} & Full Cache & \tablevalue{43.15} & \tablevalue[2.75em]{20.473} & \tablevalue{22.15} & \tablevalue[2.75em]{30.848} \\
 & SnapKV & \tablevalue{31.61} & \tablevalue[2.75em]{18.133} & \tablevalue{\underline{20.68}} & \tablevalue[2.75em]{28.225} \\
 & GUI-KV & \tablevalue{38.71} & \tablevalue[2.75em]{18.133} & \tablevalue{31.63} & \tablevalue[2.75em]{28.225} \\
 & ST-Lite & \tablevalue{31.29} & \tablevalue[2.75em]{18.133} & \tablevalue{21.04} & \tablevalue[2.75em]{28.225} \\
 & STaR-KV & \tablevalue{26.06} & \tablevalue[2.75em]{\underline{16.575}} & \tablevalue{30.73} & \tablevalue[2.75em]{\underline{26.987}} \\
 & GUI-KV-4head-mean & \tablevalue{\underline{25.83}} & \tablevalue[2.75em]{\textbf{16.574}} & \tablevalue{25.22} & \tablevalue[2.75em]{\textbf{26.985}} \\
\pacehighlightrow
 & \textbf{PACE} & \tablevalue{\textbf{25.69}} & \tablevalue[2.75em]{\underline{16.575}} & \tablevalue{\textbf{20.06}} & \tablevalue[2.75em]{\underline{26.987}} \\
\bottomrule
\end{tabular*}
\endgroup
\end{table*}

Three fixed AgentNetBench inputs each contain five screenshots and the same annotated prior actions across methods, averaging 9,336 prompt tokens.
Each input is replicated into independent requests with separate visual encoding and KV states, without padding.
We use greedy decoding with a fixed output length of 128 tokens per request.
After two warm-up runs on the shortest and longest inputs, we perform three measured runs per method and batch size, one for each input.

Compression retains 5\% of prompt positions per stored head, including eight protected positions, and retains generated KV entries.
Full Cache, PACE, STaR-KV, and GUI-KV-4head-mean store four heads; SnapKV, GUI-KV, and ST-Lite store 28.
PACE uses its screenshot-history predictor with $\gamma=0.5$.
PACE applies compression layer by layer during prefilling, while preserving full prefill attention.
Baseline settings follow Appendices~\ref{app:compression-details} and~\ref{app:native-head-comparison}.

\noindent\textbf{Measurements.}
TPOT is the first-to-last-token interval divided by 127, including the language-model head and token selection.
After selecting the first token, we release the prefill outputs, synchronize the GPU, and reset the peak memory counter.
Decode Peak is the maximum GPU memory allocated during the remaining 127 decoding steps, including resident model weights.
Latency measurements include synchronization at the measurement boundaries.

The TPOT and decode peak memory gaps between PACE and Full Cache grow from batch size one to eight.
PACE remains close to GUI-KV-4head-mean in both metrics.

\noindent\textbf{End-to-end efficiency.}
Table~\ref{tab:efficiency-batches} also reports total generation time and whole-generation peak allocated memory.
Total time includes visual encoding, prefilling, compression, and decoding.
The whole-generation peak is the maximum of the recorded prefill and decode peaks, including resident model weights.
Across the three inputs, we average TPOT and total generation time and report the maximum observed value for each memory metric.
Relative to Full Cache, PACE reduces total time and peak memory by 4.0\% and 2.8\% at batch size one, and by 9.4\% and 12.5\% at batch size eight.
The larger reductions in decoding metrics therefore translate into more modest gains over the complete generation.

\subsection{Qualitative analysis}
\label{app:case-study}

\begin{figure*}[t]
    \centering
    \includegraphics[width=\textwidth,alt={Screenshot token retention and decode attention for SnapKV, GUI-KV, and PACE on an AgentNetBench trajectory.}]{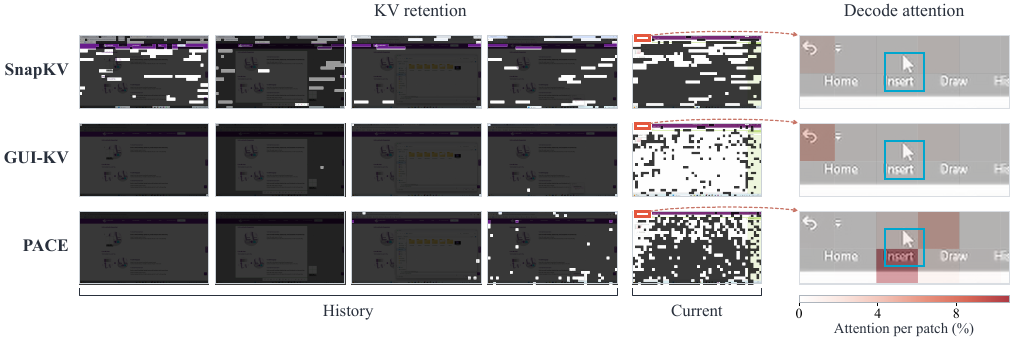}
    \caption{KV retention and decode attention on AgentNetBench. Original-color patches are retained by at least one layer and head; dark patches are never retained. Red boxes and dashed arrows identify the enlarged regions; cyan boxes mark the action target. Enlargements share the same color scale.}
    \label{fig:retention-case-study}
\end{figure*}

Figure~\ref{fig:retention-case-study} compares SnapKV, GUI-KV, and PACE on AgentNetBench with UI-TARS-1.5-7B at 3\% retention.
Methods share five screenshots and prior responses from the recorded PACE trajectory.
Retention masks combine all layers and stored heads (four for PACE; 28 for baselines).
Decode attention is averaged over layers, query heads, and decoding steps, then normalized by total attention to all screenshots.

To insert the saved screenshot into OneNote, the next action is to click ``Insert.''
SnapKV predicts scrolling the earlier webpage; GUI-KV predicts opening OneNote, which is already open.
PACE correctly predicts a click on the ``Insert'' button, and during decoding the target region receives 4.93\% of PACE's total attention to the five screenshots, compared with 0.24\% for SnapKV and 0.38\% for GUI-KV.

\section{Joint-KV sensitivity analysis}
\label{app:joint-kv-analysis}

Following OBCache~\cite{gu2026obcache}, we measure the local influence of a KV entry through the joint scaling derivative
\begin{align}
\mathbf r_i
 &= \alpha_i\big[\mathbf v_i+z_i(\mathbf v_i-\mathbf o)\big],
\label{eq:analysis-joint-derivative}\\
\delta_i &= \|\mathbf r_i\|_2^2.
\label{eq:analysis-joint-score}
\end{align}
We analyze when selecting entries by Joint-KV sensitivity can preserve evidence needed for localization more effectively than selecting by attention weights.
We first consider a single query head, holding the teacher query fixed and suppressing query and head indices.
All cache entries are eligible for selection in this simplified model.

\subsection{Target and background evidence}
Consider $n_{\mathrm{tar}}\ge1$ target entries and $n_{\mathrm{bg}}\ge1$ background entries.
Entries within each group share the same attention logit and value:
\begin{align}
z_{\mathrm{tar}} &= z,
& z_{\mathrm{bg}} &= z+\Delta,
\label{eq:analysis-group-logits}\\
\mathbf v_{\mathrm{tar}} &= \mathbf b+\mathbf u,
& \mathbf v_{\mathrm{bg}} &= \mathbf b-\mathbf u,
\label{eq:analysis-group-values}
\end{align}
where $z>0$, $\Delta>0$, $\mathbf u\ne\mathbf 0$, and $\mathbf b^\top\mathbf u=0$.
Here, $\mathbf b$ represents a shared component, while $\mathbf u$ distinguishes the target and background representations.
The logits are the original query--key dot products divided by $\sqrt{d_k}$, without an additive shift.
The two groups have equal value norms, but each target entry receives less attention:
\begin{align}
\|\mathbf v_{\mathrm{tar}}\|_2
 &= \|\mathbf v_{\mathrm{bg}}\|_2,
\label{eq:analysis-equal-norms}\\
\frac{\alpha_{\mathrm{tar}}}{\alpha_{\mathrm{bg}}}
 &= e^{-\Delta}<1.
\label{eq:analysis-attention-order}
\end{align}
Let $A$ denote the total attention mass assigned to target entries.
Then
\begin{align}
A &= \frac{n_{\mathrm{tar}}}
           {n_{\mathrm{tar}}+n_{\mathrm{bg}}e^\Delta},
\label{eq:analysis-target-mass}\\
\mathbf o &= \mathbf b+(2A-1)\mathbf u.
\label{eq:analysis-full-output}
\end{align}
Thus, increasing the number of background entries reduces the target attention mass while leaving the distinction between the two value representations unchanged.

\subsection{Ranking target evidence}
Substituting these representations into Eq.~\ref{eq:analysis-joint-derivative} gives
\begin{align}
\mathbf r_{\mathrm{tar}}
 &= \alpha_{\mathrm{tar}}
    \big[\mathbf b+\big(1+2z(1-A)\big)\mathbf u\big],
\label{eq:analysis-target-derivative}\\
\mathbf r_{\mathrm{bg}}
 &= \alpha_{\mathrm{bg}}
    \big[\mathbf b-\big(1+2(z+\Delta)A\big)\mathbf u\big].
\label{eq:analysis-background-derivative}
\end{align}
Using $\mathbf b^\top\mathbf u=0$ and defining $c=\|\mathbf b\|_2^2/\|\mathbf u\|_2^2$, we obtain
\begin{equation}
\frac{\delta_{\mathrm{tar}}}{\delta_{\mathrm{bg}}}
 = e^{-2\Delta}
   \frac{c+[1+2z(1-A)]^2}
        {c+[1+2(z+\Delta)A]^2}.
\label{eq:analysis-sensitivity-ratio}
\end{equation}
Suppose that
\begin{equation}
c+(1+2z)^2>e^{2\Delta}(c+1).
\label{eq:analysis-ranking-condition}
\end{equation}
Then there exists a threshold $A_\star\in(0,1)$ such that, for every $0<A<A_\star$,
\begin{equation}
\delta_{\mathrm{tar}}>\delta_{\mathrm{bg}},
\qquad
\alpha_{\mathrm{tar}}<\alpha_{\mathrm{bg}}.
\label{eq:analysis-ranking-reversal}
\end{equation}
To see this, the sensitivity ratio in Eq.~\ref{eq:analysis-sensitivity-ratio} decreases continuously with $A$: its numerator decreases and its denominator increases.
Its limit as $A\to0$ exceeds one under Eq.~\ref{eq:analysis-ranking-condition}, while its value at $A=1$ is smaller than one.
It therefore crosses one at a unique $A_\star$.
Thus, Joint-KV sensitivity can rank target entries above background entries despite their smaller attention weights and equal value norms.
The ranking difference comes from the interaction between the key, value, and attention output.

\subsection{Effect on coordinate prediction}
For $0<A<A_\star$ under Eq.~\ref{eq:analysis-ranking-condition}, consider a retention budget satisfying
\begin{equation}
n_{\mathrm{tar}}\le B\le n_{\mathrm{bg}}.
\label{eq:analysis-retention-budget}
\end{equation}
Attention-based selection fills the budget with background entries.
Selection based on Joint-KV sensitivity retains all target entries and $B-n_{\mathrm{tar}}$ background entries.
After deletion and attention renormalization, the target attention masses are
\begin{align}
A_{\mathrm{Attn}} &= 0,
\label{eq:analysis-attention-retention}\\
A_{\mathrm{Joint}}
 &= \frac{n_{\mathrm{tar}}}
          {n_{\mathrm{tar}}+(B-n_{\mathrm{tar}})e^\Delta}
 \ge A.
\label{eq:analysis-joint-retention}
\end{align}
To connect this retention difference to localization, consider two candidate actions that differ in one coordinate token, with all other action tokens fixed.
One candidate points inside the target and the other outside.
At the differing position, let $m$ denote the next-token logit of the correct candidate minus that of the incorrect candidate.
Assume this difference is affine in the attention output, with all other contributions fixed:
\begin{equation}
m(\mathbf o)=\beta+\mathbf w^\top\mathbf o,
\label{eq:analysis-coordinate-margin}
\end{equation}
where $\beta$ and $\mathbf w$ are the fixed offset and coefficient vector of this readout.
A positive margin favors the correct candidate.
Suppose the full cache favors the correct candidate, whereas background entries alone do not:
\begin{equation}
m(\mathbf b-\mathbf u)<0<m(\mathbf o).
\label{eq:analysis-margin-condition}
\end{equation}
Since $\mathbf o=(\mathbf b-\mathbf u)+2A\mathbf u$, these conditions imply $\mathbf w^\top\mathbf u>0$.
Therefore, the margin after attention-based selection is
\begin{equation}
m_{\mathrm{Attn}}=m(\mathbf b-\mathbf u)<0,
\label{eq:analysis-attention-margin}
\end{equation}
whereas selection based on Joint-KV sensitivity gives
\begin{equation}
\begin{aligned}
m_{\mathrm{Joint}}
 &= m(\mathbf o)+2(A_{\mathrm{Joint}}-A)\mathbf w^\top\mathbf u\\
 &\ge m(\mathbf o)>0.
\end{aligned}
\label{eq:analysis-joint-margin}
\end{equation}
Under these conditions, this selection preserves the correct pairwise coordinate preference after actual cache deletion, while attention-based selection reverses it.

This analysis illustrates how Joint-KV sensitivity can retain target evidence despite its lower attention weights.
PACE averages sensitivities over query heads and aggregates them with LFS.
When the weighted target--background score difference remains positive, this ordering is preserved in the teacher importance scores that supervise the prefill importance predictor.
\end{document}